\pdfoutput=1
\documentclass[letterpaper]{article}
\usepackage{aaai2027}
\usepackage[hyphens]{url}  \usepackage{graphicx}    \usepackage{natbib}  \usepackage{caption}   \usepackage{amsmath}
\usepackage{amssymb}
\usepackage{algorithm}
\usepackage[noend]{algpseudocode}
\DeclareMathOperator*{\argmax}{arg\,max}

\usepackage{xspace}
\newcommand{\model}{\mbox{DesignAgent}\xspace}\newcommand{\arena}{DesignArena\xspace}
\newcommand{\craft}{\texttt{craft}\xspace}
\newcommand{\refine}{\texttt{refine}\xspace}
\newcommand{\recomb}{\texttt{recombine}\xspace}
\newcommand{\webapp}[1]{App.~#1}
\newcommand{\parhead}[1]{\par\noindent\textbf{#1}\quad\ignorespaces}
\newcommand{\contriblist}{\par\noindent\hangindent=1em\hangafter=0\ignorespaces}
\newcommand{\contribitem}{\leavevmode\llap{\makebox[1em][l]{\textbullet}}\ignorespaces}
\usepackage{newfloat}
\usepackage{listings}
\DeclareCaptionStyle{ruled}{labelfont=normalfont,labelsep=colon,strut=off} 
\floatstyle{ruled}
\newfloat{listing}{tb}{lst}{}
\floatname{listing}{Listing}
\usepackage{booktabs}
  \title{DesignAgent: Efficient and Adaptive Search\\Framework for Robot Morphology Design}
 \newcommand{\homepagelink}{\href{https://ru-arcl.github.io/DesignAgent/}{\texttt{https://ru-arcl.github.io/DesignAgent/}}}
\author{
    Litao Liu\textsuperscript{*}, Pengfei Yi\textsuperscript{*}, Enze Yuan, Zilin Yuan, Haoran Du,\\
    Ishaan Myrie, Yifan Han, Wenbo Yu, Xiyu Ke, Jingjin Yu\textsuperscript{\dag}
}
\affiliations{
    Department of Computer Science, Rutgers University--New Brunswick, NJ, USA\\
    \textsuperscript{*}Equal contribution.\qquad\textsuperscript{\dag}Corresponding author.\\[1.1em]
    \homepagelink\\[0.6em]
}
 \usepackage[hyperfootnotes=false]{hyperref}
\definecolor{linknavy}{RGB}{0,0,128}
\hypersetup{colorlinks=true, linkcolor=linknavy, citecolor=linknavy, urlcolor=linknavy}

\makeatletter
\begin{document}

\maketitle
\begingroup
\makeatletter
\renewcommand\@makefntext[1]{\noindent#1}\makeatother
\footnotetext{\raggedright Contact: Litao Liu (litao.liu@rutgers.edu) and Pengfei Yi (yipengfei2024@ia.ac.cn). Work done while Pengfei Yi, Yifan Han, and Wenbo Yu were interns at Rutgers.\par\noindent Correspondence to Jingjin Yu (jingjin.yu@cs.rutgers.edu).}
\endgroup

\begin{figure*}[t]
\centering
\includegraphics[width=\textwidth]{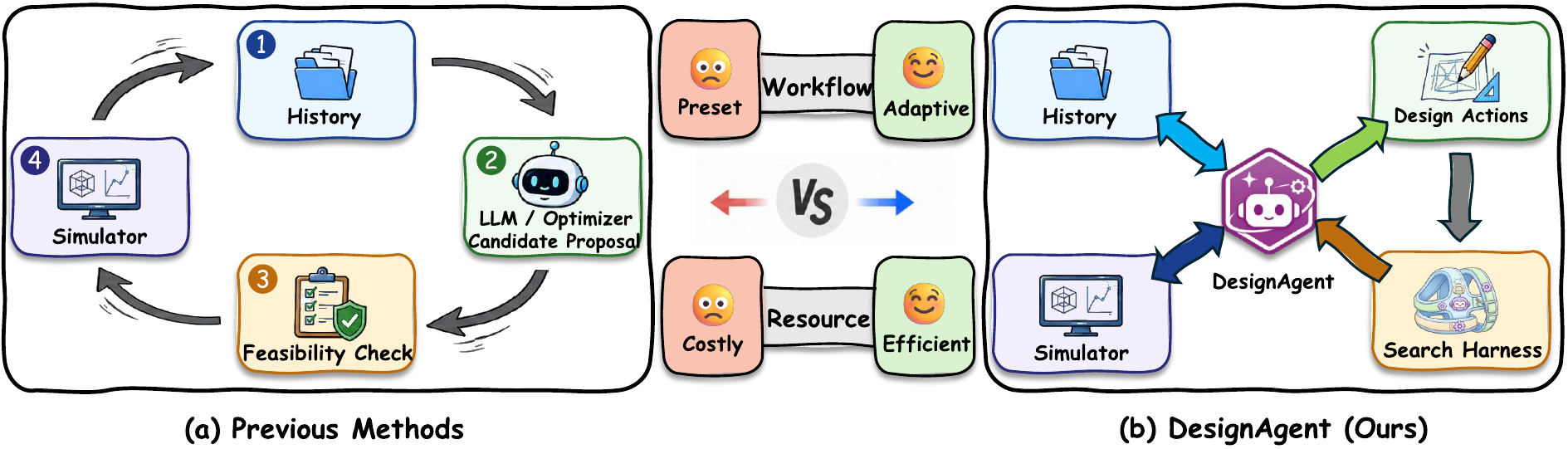}
\caption{\textbf{\model{} versus prior design-search methods.} (a) Prior methods use a preset propose--validate--simulate loop with costly per-candidate search. (b) \model{} adaptively orchestrates design history, domain tools, simulation, and search.}
\label{fig:intro}
\end{figure*}

\begin{abstract}
Designing high-performing artifacts under hard validity constraints and expensive evaluations remains challenging. LLM-based methods often spend substantial tokens on low-level design edits, whereas specialized optimizers typically require offline data collection and model training. We present DesignAgent, a model-agnostic agentic search framework that separates strategic reasoning from low-level design operations. At each iteration, the LLM formulates a testable design hypothesis and selects a high-level search action with explicit arguments, while grammar-aware tools generate, validate, and evaluate candidate designs. We instantiate DesignAgent for robot morphology design in RoboGrammar and introduce DesignArena, a controlled benchmark that compares methods under a shared grammar, controller, terrain, and evaluation budget. On the Flat terrain, the best DesignAgent runs with Claude Opus 4.8 and with the best-performing open-weight model reach rewards of 6.12 and 6.07, compared with 5.70 for GLSO, the strongest baseline, without offline data collection or model pretraining. DesignAgent runs approximately $18\times$ faster than GLSO including its offline setup and uses approximately $17\times$ fewer LLM tokens per simulation than a RoboMorph-style re-prompting loop. A learned experience gate further improves reward by up to 0.56 over the ungated variant and reaches 99.0\% of the full-budget performance using only one-tenth of the simulation budget.
\end{abstract}

\section{Introduction}

Design is a goal-directed process of proposing, testing, and refining alternatives under constraints and feedback. It requires several capabilities central to artificial intelligence, including abstraction, planning, constraint satisfaction, tool use, and feedback-driven search. A concrete example is selecting robot morphology: a robot's body is not merely a visual artifact, but a physical system that must be valid, controllable, and effective on the target terrain.

Existing methods have made substantial progress in this setting. RoboGrammar defines a graph grammar that generates valid robot morphologies and searches the resulting symbolic space using graph-based heuristics \cite{zhao2020robogrammar}. GLSO improves sample efficiency by learning a grammar-guided latent representation and applying Bayesian optimization \cite{hu2023glso}. Recently, RoboMorph shows that large language models can improve robot morphologies in an evolutionary loop \cite{qiu2024robomorph}, allowing search to incorporate textual descriptions and feedback.

Despite different proposal mechanisms, these approaches retain a largely preset workflow, as illustrated in Fig.~\ref{fig:intro}. An LLM or optimizer proposes candidates, a feasibility checker validates them, a simulator evaluates them, and the loop repeats. This workflow introduces different costs across method families. LLM-based methods spend substantial tokens on candidate-level mutations, validity correction, and repeated processing of the same grammar context. Latent-space optimizers such as GLSO require offline data collection, representation learning, and an additional optimization pipeline. Repeated operations, including grammar repair, neighborhood generation, and duplicate removal, can instead be executed efficiently and exactly by deterministic domain tools.

This observation shifts the question from who proposes the next candidate to how intelligence should be distributed across search. We argue that language models are most useful for interpreting evidence, forming testable hypotheses, balancing exploration and exploitation, and selecting search operations. Repeated, mechanical, and validity-critical tasks should instead be handled by exact domain tools.

Based on this insight, we introduce \model{}, a model-agnostic agentic framework for constraint-grounded design. As illustrated in Fig.~\ref{fig:intro}, \model{} replaces the preset proposal loop with an agent-centric orchestration loop that adapts to the evolving design history. At each iteration, a frozen LLM receives a compact summary of the history. It then states a falsifiable design hypothesis and selects a typed design action with explicit arguments. Grammar-aware tools turn this decision into feasible candidates, run local search around promising designs, and remove invalid or duplicate proposals before simulation. Simulator outcomes update the design history for the next iteration.

We further introduce \arena{}, a controlled benchmark for robot morphology design. \arena{} fixes the grammar, controller, terrains, random seeds, evaluation budget, and metrics, enabling apples-to-apples comparisons across diverse search paradigms. On the Flat terrain, the best \model{} runs with Claude Opus 4.8 and with the best-performing open-weight model reach rewards of 6.12 and 6.07, compared with 5.70 for GLSO, the strongest baseline, without requiring offline data collection or VAE pretraining. \model{} is approximately $18\times$ faster than GLSO once GLSO's offline data collection and training are counted, and uses approximately $17\times$ fewer LLM tokens per simulation than a RoboMorph-style re-prompting loop. Additional instantiations on molecular optimization and soft-robot co-design demonstrate the framework's portability by replacing only the domain-specific tools. Our contributions are:

\contriblist
\contribitem We propose \model{}, a model-agnostic agentic framework that uses an LLM to orchestrate classical design operators: the LLM states a testable hypothesis and selects a typed action, while grammar-aware tools realize, validate, and evaluate the candidates.\\
\contribitem We instantiate \model{} for robot morphology design and extend RoboGrammar into \arena{}, a controlled benchmark of twelve terrains with a shared grammar, controller, and evaluation budget.\\
\contribitem Experiments show that \model{} is competitive with or better than graph-search, latent-optimization, and LLM-based baselines at a fraction of their setup and token cost, outperforms same-tool non-LLM controllers, and transfers to molecular and soft-robot design.
\par

\begin{figure*}[t]
\centering
\includegraphics[width=\linewidth]{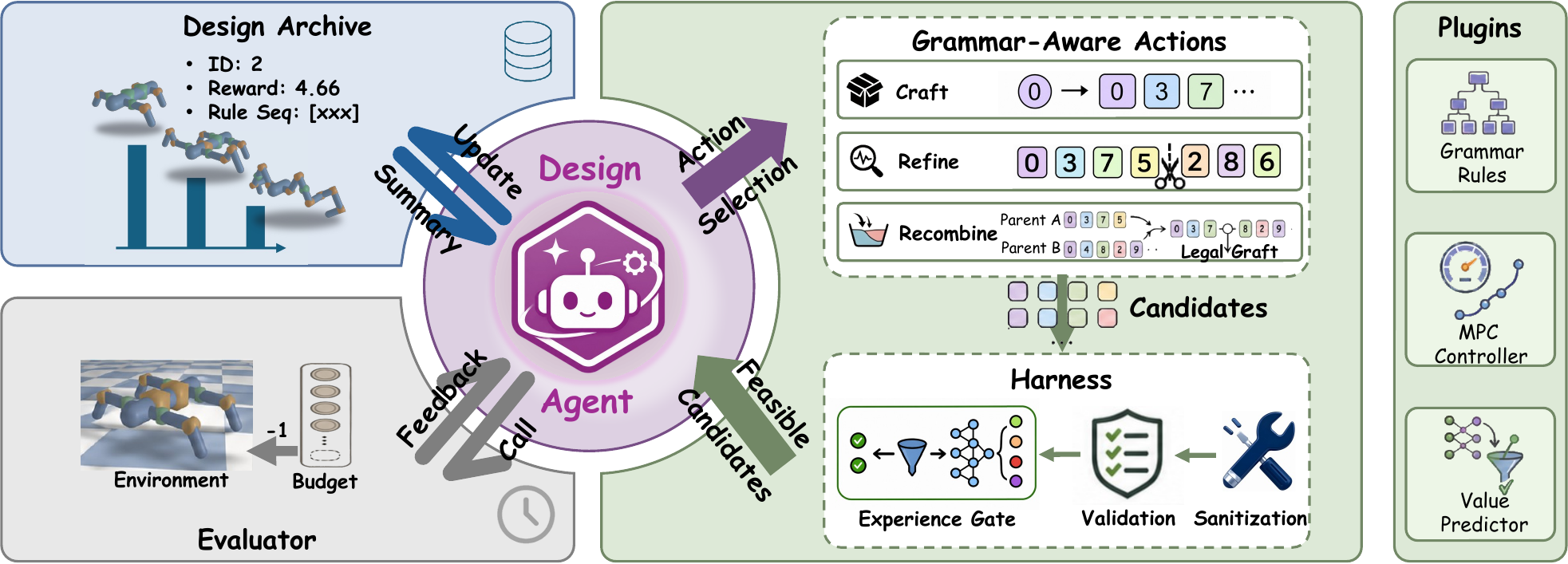}
\caption{\textbf{The search loop of \model{}.} The LLM policy summarizes the measured archive, proposes a hypothesis, and selects a typed action. The grammar-aware tools and search harness turn it into feasible candidates, the simulator evaluates them, and the outcomes update the archive for the next iteration.}
\label{fig:arch}
\end{figure*}

\section{Related Work}

\parhead{Graph-based robot morphology design.} Robot design is often formulated as discrete search over bodies and controllers. Neural-graph evolution searches graph-structured designs with costly evaluations~\cite{wang2019neural}. RoboGrammar structures this space with graph grammar rules that generate valid, interpretable, terrain-optimized robots~\cite{zhao2020robogrammar}, and later work extends graph search to multiple objectives~\cite{xu2021multi}; GLSO instead learns a grammar-guided latent space for Bayesian optimization~\cite{hu2023glso}. Related generative, interactive, and co-design methods optimize modular bodies, soft robots, or morphology--control pairs~\cite{hu2022modular,song2024morphvae,schaff2022n,yuan2021transform2act,wang2023preco,schulz2017interactive,spielberg2017functional}. All search through predefined operators, learned representations, or fixed pipelines; we instead retain the explicit grammar and simulator but let a language-guided agent steer the search.

\parhead{LLM-guided design and optimization.} LLMs have recently been used for robot design. RoboMorph uses an LLM inside an evolutionary loop over grammar-structured modular robots~\cite{qiu2024robomorph}. Related work studies language-based soft modular robots~\cite{ma2024exploration}, text-conditioned evolution~\cite{ringel2025text2robot}, and robot design data~\cite{le2025robodesign1m}. LASeR reflects on the search history to steer robot design~\cite{song2025laser}, and Evolution of Heuristics co-evolves heuristic ideas with their code~\cite{liu2024eoh}, so language-level guidance of evolutionary search is not new. More broadly, LLMs act as proposal or variation operators for programs, prompts, reward functions, materials, and molecules~\cite{romera2024funsearch,ma2024eureka,yang2024opro,wang2024molleo,jablonski2024llmatdesign}. In most of these methods the LLM still writes each candidate, so strategy and low-level variation are coupled and every evaluated design costs LLM tokens. LLMatDesign~\cite{jablonski2024llmatdesign} separates the two, but each LLM decision still yields one candidate. \model{} differs in what one decision drives: it schedules typed classical operators and supplies their arguments, while grammar-aware tools construct, repair, deduplicate, and evaluate the candidates, so one strategic decision is expanded into many valid trials. Each hypothesis, action, and outcome is recorded, so every evaluated design carries a rationale.

\parhead{LLM agents and tool use.} LLM agents extend language models with planning, tool use, and feedback-driven revision, as in Toolformer~\cite{schick2023toolformer}, ReAct~\cite{yao2023react}, Reflexion~\cite{shinn2024reflexion}, Voyager~\cite{wang2023voyager}, and software-engineering agents that act on files, tests, and terminals~\cite{yang2024swe,wang2024executable}. These are evaluated mostly on web, coding, or embodied tasks whose output is an action sequence, program patch, or textual answer~\cite{yao2022webshop,nakano2021webgpt,shridhar2020alfworld}. Grammar-based design differs: the agent must construct an artifact, satisfy hard structural constraints, and improve it through a costly evaluator. \model{} targets this gap by pairing strategic reasoning with typed design tools, an elite archive, and simulator feedback.

\section{The Constraint-Grounded Design Problem}
\label{sec:problem}

We study constraint-grounded design, in which an artifact must satisfy hard validity constraints and can only be judged by an evaluator. Validity is a precondition for measurement, and evaluator calls are the binding resource. We formalize this as the task that \model{} and every baseline solve.

\parhead{Grammar and feasibility.} A design is an executable construction trace $x\in\mathcal{L}$. In our robot-design instantiation, $x$ is a RoboGrammar rule sequence. The feasible subset $\mathcal{C}\subseteq\mathcal{L}$ contains traces that replay legally under the grammar and compile into simulable artifacts. A grammar-aware feasibility operator $\Pi_{\mathcal{C}}:\mathcal{L}\rightarrow\mathcal{C}\cup\{\bot\}$ validates each trace, attempts to repair it, and returns $\bot$ when no legal completion is found. In practice $\Pi_{\mathcal{C}}$ checks only grammar legality, so legal designs that fail in simulation are scored as failures (Sec.~\ref{sec:metrics}).

\parhead{Evaluator and budget.} Given a task condition $\tau$, each feasible design is scored by a costly evaluator $E(x,\tau)$, here the RoboGrammar MPC simulation on terrain $\tau$. It returns only a scalar score of the simulated robot's locomotion performance, and a run may call it at most $B$ times. Failed simulations also count against $B$, while cached designs are not re-simulated. Feasibility checking, repair, duplicate removal, and surrogate scoring do not consume $B$.

\parhead{Objective.} A design task is the tuple $(\mathcal{L},\mathcal{C},E,B,\tau)$. A search method adaptively selects a query set $Q\subseteq\mathcal{C}$ with $|Q|\leq B$, each query allowed to depend on previous outcomes, and returns its best measured design,
\begin{equation}
x^\star=\argmax_{x\in Q}E(x,\tau),\qquad Q\subseteq\mathcal{C},\quad |Q|\leq B.
\label{eq:problem}
\end{equation}
Under a fixed budget $B$, performance depends on which feasible designs a method chooses to evaluate.

\section{DesignAgent}
\label{sec:method}

Under Eq.~\eqref{eq:problem}, a search method controls only which feasible designs receive the evaluation budget. \model{} separates this choice into strategy and execution. A frozen LLM decides where to search, while grammar-aware tools determine how to realize candidates, so that little budget is spent on invalid designs and none on duplicates. Fig.~\ref{fig:arch} shows the loop over the archive, policy, tools, search harness, and simulator. Each iteration, the policy summarizes the archive, states a design hypothesis, and selects a typed action. The tools enforce constraints, repair candidates, and optionally apply experience-guided gating before simulation, after which rewards update the archive. Logging each hypothesis, action, and outcome yields an auditable trace, more informative than a raw LLM transcript or reward-only optimization log.

\subsection{Archive-Guided Search Policy}
\label{sec:method-state}

\parhead{Design representation.}
Each domain supplies a feature map $\phi:\mathcal{L}\rightarrow\mathbb{R}^{p}$, shared by the archive, policy summary, and value model. For RoboGrammar, a trace $x=(r_1,\ldots,r_T)$ over $R$ production rules is represented by its rule-count histogram $h(x)\in\mathbb{Z}_{\ge0}^{R}$ and structural statistics $g(x)$:
\begin{equation}
 h_k(x)=\sum_{t=1}^{T}\mathbf{1}[r_t=k],\quad
 \phi(x)=[\,h(x)\,;\,g(x)\,],
\label{eq:phi-hist}
\end{equation}
one count $h_k$ for each rule $k\in\{1,\dots,R\}$. $h(x)$ records what a design is built from, while $g(x)$ records properties of the compiled robot; the exact statistics are given in Sec.~\ref{sec:instantiation-robot}.

\parhead{Design archive.}
Let $q_i\leq B$ be the number of evaluator calls consumed before iteration $i$. The archive holds every feasible design measured so far in the current run,
\begin{equation}
\mathcal{A}_i=\bigl\{(x_j,y_j,\phi(x_j))\bigr\}_{j=1}^{q_i},
\; y_j=E(x_j,\tau).
\label{eq:archive}
\end{equation}
We write $\mathrm{supp}(\mathcal{A}_i)$ for its designs, $b_i=\max_{j\leq q_i}y_j$ for the incumbent reward, and $\mathrm{elite}_k(\mathcal{A}_i)$ for its top-$k$ entries. The archive serves as policy memory, a source of elites for \refine{} and \recomb{}, and a cache preventing duplicate evaluations. Every run starts from an empty archive.

\parhead{Strategic policy.}
The search state $s_i=(\tau,\mathcal{A}_i,\eta_{1:i-1},B-q_i)$ is compressed into a textual summary $\Sigma(s_i)$ with the task, top elites and their features, recent hypotheses and outcomes, archive progress, and remaining budget. The policy then emits a hypothesis, a typed action, and its arguments:
\begin{align}
(\eta_i,a_i,\theta_i)&\sim\pi\!\left(\cdot\mid\Sigma(s_i)\right),\label{eq:policy}\\
a_i&\in\mathbb{A}(\mathcal{A}_i)\subseteq\{\craft,\refine,\recomb\}.\notag
\end{align}
The admissible set depends on the archive: \craft{} is always available, \refine{} needs one elite, and \recomb{} two. The arguments $\theta_i$ are a proposed rule sequence for \craft{}, an elite index for \refine{}, and a parent and a donor elite for \recomb{}, and the executor validates them before any evaluation (\webapp{E}). The hypothesis $\eta_i$ states a testable belief about what works on terrain $\tau$, such as whether wider support, bilateral symmetry, or a different limb arrangement will help. 
It shapes the search only through the action and arguments it accompanies and through later prompts that list recent hypotheses and outcomes, so later decisions and readers see the reasoning behind past outcomes, not just scalar reward.

\subsection{Landscape-Driven Search Actions}
\label{sec:method-tools}

\begin{figure}[t]
\centering
\includegraphics[width=\columnwidth]{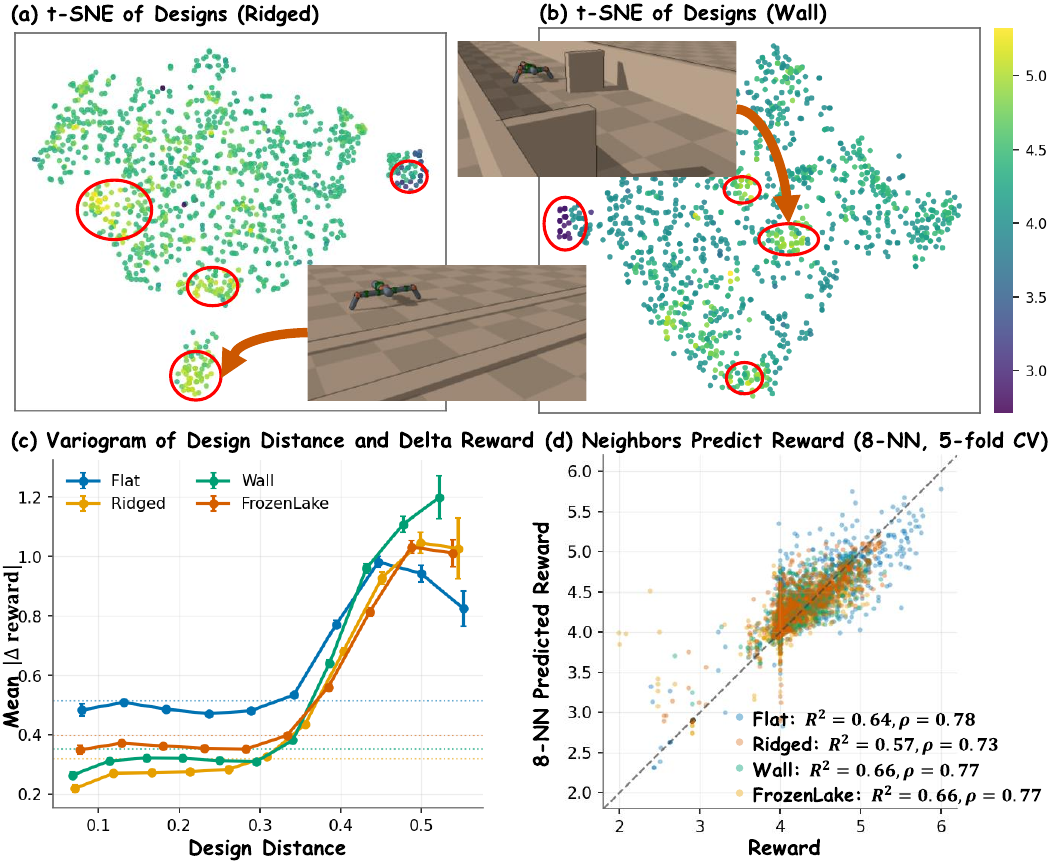}
\caption{\textbf{Locality of RoboGrammar.} \textbf{(a,b)} t-SNE of designs on Ridged and Wall. \textbf{(c)} reward-distance variogram. \textbf{(d)} $8$-NN held-out reward prediction across four terrains.}
\label{fig:locality}
\end{figure}

\parhead{Design landscape structure.}
\label{sec:method-local}
Which moves deserve budget depends on how reward is distributed over the design space. Local improvement, on which evolutionary and memetic search depend~\cite{moscato1989evolution,eiben2015introduction}, pays off only when a design near a measured elite is more informative than a fresh sample. From the rule-count histogram of Eq.~\eqref{eq:phi-hist} we form the length-normalized rule-frequency vector $\bar h(x)=h(x)/T\in\Delta^{R-1}$, a point on the probability simplex encoding a design's compositional recipe independently of trace length, and define the design distance
\begin{equation}
d(x,x')=\left\lVert\bar h(x)-\bar h(x')\right\rVert_2,
\label{eq:distance}
\end{equation}
then measure reward locality with the first-order variogram
\begin{equation}
\gamma(u)=\mathbb{E}\!\left[\left|E(x,\tau)-E(x',\tau)\right|\mid d(x,x')=u\right],
\label{eq:variogram}
\end{equation}
estimated over distance bins. A variogram that rises from a low floor indicates locality. Nearby designs have similar rewards, but this relationship weakens with distance. A flat curve would instead imply that local refinement is no more informative than global sampling. Fig.~\ref{fig:locality} supports this structure using three complementary analyses. The t-SNE views show coherent high-reward regions rather than isolated winners; the variogram rises from a low floor as design distance grows; and an $8$-nearest-neighbor predictor recovers a held-out design's reward from its neighbors with $R^2$ between $0.57$ and $0.66$. The landscape therefore carries exploitable local structure, and it holds more than one good region.

\parhead{Three typed actions.}
These findings and the empty initial archive fix the action set. \refine{} exploits local structure, varying a measured elite within its basin. \recomb{} bridges the separated high-reward regions of Fig.~\ref{fig:locality}(a,b) by composing motifs from two elites, which local variation alone rarely reaches. \craft{} initializes and explores, building a fresh design to reach regions no elite occupies.

\parhead{Bounded exploitation.}
Locality is finite, so \refine{} alone cannot carry the search. Past the correlation range of Fig.~\ref{fig:locality}(c), an elite says little about distant designs, and repeated \refine{} saturates inside one basin. Archive stagnation signals an exhausted basin. $\Sigma(s_i)$ reports whether the archive has improved over a recent window, and when it stalls the policy switches to \craft{} or \recomb{}. The same diagnostic that makes \refine{} worthwhile tells the policy when to stop refining.

\parhead{Relation to evolutionary search.}
Inspired by evolutionary search~\cite{holland1992adaptation,goldberg2013genetic,eiben2015introduction}, \craft{}, \refine{}, and \recomb{} play the roles of initialization or restart, mutation, and crossover. 
The control architecture differs. A conventional genetic algorithm uses fixed population updates and operator probabilities. \model{} instead chooses an operator online from task semantics, measured elites, archive stagnation, and remaining budget, and pairs it with an explicit hypothesis. 

\parhead{Operator realization and candidate pool.}
Each action is implemented by a domain-specific operator $\Psi_a$ that maps the action arguments and the archive to a raw candidate pool:
\begin{align}
\Psi_{\craft}(\theta_i,\mathcal{A}_i)&\subseteq\mathcal{L},
&&\text{trace proposed in } \theta_i,\notag\\
\Psi_{\refine}(\theta_i,\mathcal{A}_i)&\subseteq\mathcal{N}(x_e),
&&x_e\in\mathrm{elite}_k(\mathcal{A}_i),\label{eq:realizers}\\
\Psi_{\recomb}(\theta_i,\mathcal{A}_i)&\subseteq
\mathcal{X}(x_e,x_{e'}),
&&x_e,x_{e'}\in\mathrm{elite}_k(\mathcal{A}_i).\notag
\end{align}
For a trace $x=(r_1,\dots,r_T)\in\mathcal{C}$, the neighborhood that realizes \refine{} is generated by two constraint-preserving edits at a cut point $t$,
\begin{equation}
\mathcal{N}(x)=\textstyle\bigcup_{t}\mathrm{regrow}_t(x)\;\cup\;\bigcup_{t}\mathrm{point}_t(x),
\label{eq:neighborhood}
\end{equation}
where $\mathrm{regrow}_t$ keeps the prefix $r_{1:t}$ and resamples a legal suffix, while $\mathrm{point}_t$ first forces a different legal decision at step $t$ and only then recompletes, so it always alters the trace at the cut point. \recomb{} reaches across two traces, applying a third edit to a parent--donor pair,
\begin{equation}
\mathcal{X}(x,x')=\textstyle\bigcup_{t}\mathrm{graft}_t(x,x'),
\label{eq:recomb}
\end{equation}
where $\mathrm{graft}_t$ keeps the parent prefix $r_{1:t}$, appends decisions of the donor $x'$ that remain legal at the running state, and recompletes. Every suffix is drawn from decisions the grammar admits at the current state, so all three edits return grammar-legal traces by construction. Only \craft{} can emit an illegal trace, since its proposals come from the policy rather than a grammar edit, so the pool is passed through the feasibility operator $\Pi_{\mathcal{C}}$ and stripped of designs already evaluated:
\begin{equation}
P_i=\Pi_{\mathcal{C}}\!\left(\Psi_{a_i}(\theta_i,\mathcal{A}_i)\right)
\setminus\mathrm{supp}(\mathcal{A}_i).
\label{eq:candidate-pool}
\end{equation}
Repair and rejection therefore precede every evaluator call rather than follow a wasted one, and one strategic decision fans out into many feasible candidates while paying the LLM cost once per search direction. In practice, each decision yields one anchor candidate followed by automatic local-search rounds, detailed with sampling and repair in \webapp{E}.

\begin{algorithm}[t]
\small
\caption{\model{} search loop}
\label{alg:designagent}
\begin{algorithmic}[1]
\Require task $\tau$, policy $\pi$, constraints $\mathcal{C}$ with feasibility operator $\Pi_{\mathcal{C}}$, evaluator $E$, feature map $\phi$, budget $B$, iteration cap $N$, optional value model $V_\theta$
\Ensure best feasible design $x^\star$, optimization log $\mathcal{O}$
\State $\mathcal{A}\gets\varnothing$, \ $\mathcal{O}\gets\varnothing$, \ $x^\star\gets\bot$, \ $b\gets-\infty$, \ $q\gets 0$, \ $i\gets 0$
\While{$q<B$ \textbf{and} $i<N$}
  \State $i\gets i+1$
  \State $(\eta_i,a_i,\theta_i)\sim\pi(\cdot\mid\Sigma(s_i))$
    \Comment{hypothesis, action, args}
  \State $\mathcal{P}\gets\Psi_{a_i}(\theta_i,\mathcal{A})$
    \Comment{over-generate candidates}
  \State $\mathcal{P}\gets\Pi_{\mathcal{C}}(\mathcal{P})\setminus\mathrm{supp}(\mathcal{A})$
    \Comment{repair, drop duplicates}
  \If{$V_\theta\neq\bot$}
    \State $\mathcal{P}\gets\textsc{Gate}(\mathcal{P},V_\theta,b)$
      \Comment{Eq.~\eqref{eq:gate}}
  \EndIf
  \State $X_i\gets$ first $\min(|\mathcal{P}|,\,B-q)$ elements of $\mathcal{P}$; \ $Y_i\gets\varnothing$
    \Comment{$\mathcal{P}$ ordered}
  \For{$x\in X_i$}
    \State $y\gets E(x,\tau)$, \ $q\gets q+1$, \ $Y_i\gets Y_i\cup\{y\}$
    \State $\mathcal{A}\gets\mathcal{A}\cup\{(x,y,\phi(x))\}$
    \If{$y>b$}
      \State $(x^\star,b)\gets(x,y)$
    \EndIf
  \EndFor
  \State $\mathcal{O}\gets\mathcal{O}\cup\{(i,\eta_i,a_i,X_i,Y_i)\}$
    \Comment{audit trace}
\EndWhile
\State \Return $x^\star,\ \mathcal{O}$
\end{algorithmic}
\end{algorithm}

\subsection{Search Harness}
\label{sec:method-harness}

The harness reduces the raw candidate pool to the designs that reach the evaluator. It repairs or drops infeasible traces, removes archived designs, and, given an optional value model, screens the remainder by predicted value before simulation.

\parhead{Experience-guided value gate.}
\label{sec:method-experience}\label{def:surrogate}\label{def:gate}
An optional gated variant reuses past measurements much as an experienced designer draws on previous projects to judge which directions are worth a costly build. Let $\mathfrak{D}=\{(\tau_k,\phi(x_k),y_k)\}_k$ collect the evaluations logged by earlier runs, which are not charged to the budget $B$. A bootstrap ensemble $\{V_{\theta_m}\}_{m=1}^{M_e}$, fit on $\mathfrak{D}$ offline and frozen during search, predicts a task-conditioned mean and epistemic spread,
\begin{equation}
\begin{aligned}
\mu(x,\tau)&=\frac{1}{M_e}\sum_{m=1}^{M_e}V_{\theta_m}(\phi(x),\tau),\\
\sigma(x,\tau)&=\operatorname{std}_{m}V_{\theta_m}(\phi(x),\tau).
\end{aligned}
\label{eq:vf-mu-sigma}
\end{equation}

To evaluate $n$ designs, the harness over-generates about $\lambda n$ feasible candidates, scores them optimistically with
\begin{equation}
\alpha(x,\tau)=\mu(x,\tau)+\beta\sigma(x,\tau),
\label{eq:ucb}
\end{equation}
and simulates the best $n$ not far below the incumbent,
\begin{equation}
X_i=\operatorname*{arg\,top\text{-}n}_{x\in P_i^{\delta}}\alpha(x,\tau),
\,
P_i^{\delta}=\{x\in P_i:\alpha(x,\tau)\geq b_i-\delta\},
\label{eq:gate}
\end{equation}

with $\beta,\delta\geq0$. When fewer than $n$ candidates clear the threshold $b_i-\delta$, fewer are simulated. The uncertainty bonus $\beta\sigma$ protects unfamiliar candidates, while the threshold discards only proposals the ensemble is confident fall far below the incumbent. The gate reallocates budget without changing the evaluator or objective. Without a value model, the harness reduces to direct selection from $P_i$. We defer model architecture, calibration, data provenance, and other details to \webapp{H}. Algorithm~\ref{alg:designagent} summarizes the loop, which stops at the budget or iteration limit and returns the best design.

\begin{figure*}[t]
\centering
\includegraphics[width=\textwidth]{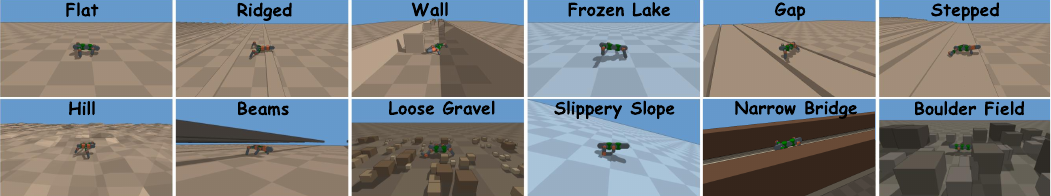}
\caption{\textbf{The \arena{} terrain suite.} Twelve terrains, each with a \model{}-designed robot. Six from~\cite{zhao2020robogrammar}, Hill from its released code, Beams terrain from~\cite{qiu2024robomorph}, and four new (Loose Gravel, Slippery Slope, Narrow Bridge, Boulder Field).}
\label{fig:terrain-suite}
\par\medskip
\centering
\small
\setlength{\tabcolsep}{0.35mm}
\renewcommand{\arraystretch}{1.05}
\begin{tabular*}{\textwidth}{@{\extracolsep{\fill}}lccccccccccccccccccc@{}}
\toprule
& \multicolumn{7}{c}{Frontier API} & \multicolumn{10}{c}{Open-weight} & \multicolumn{2}{c}{Search} \\
\cmidrule(lr){2-8}\cmidrule(lr){9-18}\cmidrule(l){19-20}
Terrain & \rotatebox{90}{Gemini 3.5} & \rotatebox{90}{Gemini 3.1} & \rotatebox{90}{GPT-5.6} & \rotatebox{90}{GPT-5.5} & \rotatebox{90}{Fable 5} & \rotatebox{90}{Opus 4.8} & \rotatebox{90}{Grok 4.3} & \rotatebox{90}{Gemma-4} & \rotatebox{90}{Gemma-3} & \rotatebox{90}{Mistral} & \rotatebox{90}{Phi-4} & \rotatebox{90}{Qwen3-VL} & \rotatebox{90}{Qwen3.5} & \rotatebox{90}{QwQ} & \rotatebox{90}{Llama-3} & \rotatebox{90}{DeepSeek} & \rotatebox{90}{gpt-oss} & \rotatebox{90}{GLSO} & \rotatebox{90}{RoboGr.} \\
\midrule
Flat & 5.15 & 5.34 & 5.27 & 5.52 & 5.87 & \textbf{6.12} & 5.52 & \underline{6.07} & 5.59 & 5.80 & 5.49 & 5.63 & 5.19 & 5.71 & 5.65 & 5.62 & 6.02 & 5.70 & 5.11 \\
Gap & 4.66 & 5.25 & 4.99 & 5.10 & 5.30 & 5.12 & 4.91 & \textbf{5.49} & 4.99 & 5.24 & 5.21 & 5.18 & 5.05 & 4.79 & 4.70 & 4.88 & \underline{5.35} & 4.99 & 4.62 \\
Stepped & 4.59 & 4.52 & 5.06 & 4.68 & 4.92 & \underline{5.07} & 4.69 & 4.52 & 4.51 & \textbf{5.08} & 4.43 & 4.66 & 4.64 & 4.49 & 4.54 & 4.49 & 4.75 & 4.83 & 4.49 \\
Ridged & 5.00 & 5.12 & \textbf{5.31} & 4.80 & 5.10 & 5.05 & 4.84 & 5.07 & 4.88 & 5.10 & 5.07 & \underline{5.13} & 4.83 & 5.03 & 4.71 & 4.97 & 5.04 & 5.11 & 4.63 \\
Wall & 4.68 & 4.81 & 4.74 & 4.71 & 5.09 & \textbf{5.49} & 4.72 & 5.29 & 5.09 & 5.16 & 5.08 & \underline{5.43} & 5.33 & 4.64 & 5.11 & 5.07 & 5.32 & 5.37 & 4.56 \\
Frozen Lake & 5.06 & 4.81 & 4.59 & 5.03 & 5.17 & \textbf{5.43} & 5.21 & 5.19 & 5.26 & 5.09 & \underline{5.41} & 5.27 & 5.06 & 5.25 & 4.79 & 5.00 & 5.34 & 5.31 & 4.63 \\
Hill & 5.32 & 5.11 & 5.07 & 5.62 & \textbf{5.77} & 5.08 & 4.59 & 5.43 & 5.39 & 5.53 & 5.23 & 5.41 & 5.43 & 5.55 & 5.13 & 5.24 & \underline{5.64} & 5.58 & 5.07 \\
Beams & 5.41 & 5.27 & 4.69 & \underline{6.07} & 5.74 & 5.72 & 5.15 & 5.79 & 5.82 & 5.88 & 5.45 & 5.83 & 5.52 & 5.25 & 5.01 & \textbf{6.08} & 5.78 & 6.06 & 5.37 \\
Loose Gravel & 4.39 & 4.35 & 4.37 & 4.33 & 4.42 & 4.47 & 4.38 & 4.79 & 4.55 & \underline{4.84} & \textbf{4.94} & 4.78 & 4.74 & 4.77 & 4.59 & 4.69 & 4.62 & 4.76 & 4.35 \\
Slippery Slope & 4.61 & \textbf{4.86} & 4.59 & 4.42 & \underline{4.83} & 4.82 & 4.41 & 4.78 & 4.67 & 4.49 & 4.44 & 4.76 & 4.59 & 4.68 & 4.73 & 4.45 & 4.65 & 4.61 & 4.36 \\
Narrow Bridge & 5.47 & 5.76 & 5.86 & 5.67 & \underline{5.87} & \textbf{5.89} & 5.42 & 5.71 & 5.43 & 5.83 & 5.59 & 5.71 & 5.57 & 5.61 & 5.66 & 5.41 & 5.56 & 5.63 & 5.21 \\
Boulder Field & 4.75 & 4.65 & 4.77 & \underline{4.93} & 4.49 & \textbf{4.98} & 4.70 & 4.50 & 4.77 & 4.82 & 4.70 & 4.56 & 4.67 & 4.74 & 4.50 & 4.46 & 4.81 & 4.76 & 4.41 \\
\bottomrule
\end{tabular*}
\captionof{table}{\textbf{DesignArena tournament.} Best reward on twelve terrains for seventeen LLM backbones, GLSO, and RoboGrammar. Each entry is the best of five seeds, and the top two per terrain are in bold and underlined. Mean $\pm$ std is in \webapp{D}.}
\label{tab:terrain-reward}
\end{figure*}

\subsection{RoboGrammar Instantiation}
\label{sec:instantiation-robot}
A robot design is a RoboGrammar rule sequence $x=(r_1,\ldots,r_T)$. The feasibility operator $\Pi_{\mathcal{C}}$ replays the grammar from the axiom graph, masks inapplicable rules, completes legal prefixes, and rejects sequences that cannot compile into a robot~\cite{zhao2020robogrammar}; the evaluator $E$ is the fixed RoboGrammar MPC pipeline on terrain $\tau$. The feature map concatenates the $20$-rule usage histogram ($R=20$) with a seven-dimensional structural block $g(x)$, so each design is described by $p=27$ numbers.

Every entry of $g(x)$ is a cheap pre-simulation statistic of the trace or the compiled robot graph: the trace length $T$, the distinct-rule count $\nu(x)=\lvert\{r_1,\dots,r_T\}\rvert$, the connected-component count $\kappa(x)$, the link (limb) count $L(x)$, the robot-graph node count $\omega(x)$, a self-collision flag $c(x)\in\{0,1\}$, and the total material volume $\mathrm{Vol}(x)=\sum_{j}\bigl(\pi\varrho_j^{2}\ell_j+\tfrac{4}{3}\pi\varrho_j^{3}\bigr)$ over the capsule links, each a cylinder of radius $\varrho_j$ and length $\ell_j$ closed by two hemispherical caps. Each entry is divided by a fixed constant so the block is $O(1)$, and the local-search geometry uses the normalized rule-frequency block $\bar h(x)$.

Algorithm~\ref{alg:designagent} presents the full loop. Each iteration logs its hypothesis, typed action, evaluated designs, and rewards in $\mathcal{O}$, returned with $x^\star$. The framework itself is domain-agnostic, and \webapp{A} applies it to molecules and soft robots.

\section{Experiments}
\label{sec:experiments}

Our experiments answer three questions:
\contriblist
\contribitem What advantages does \model{} offer over graph-search, latent-optimization, and LLM-based methods?\\
\contribitem Which LLMs make the strongest design decisions, and how does their relative performance vary across terrains?\\
\contribitem How much does each component, including the LLM controller itself, contribute to the overall performance of \model{}?

\subsection{Setup}

\parhead{Benchmark.}
Fig.~\ref{fig:terrain-suite} shows \arena{}, a twelve-terrain locomotion-design benchmark of eight terrains reused from prior robot-design work plus four new ones. All methods share the same RoboGrammar grammar, terrains, and MPC evaluator. Within \model{}, the backbone comparison changes only the LLM, and the controller comparison of Sec.~\ref{sec:results} changes only the high-level controller.

\parhead{Metrics.}
\label{sec:metrics}
We use RoboGrammar's forward-locomotion reward~\cite{zhao2020robogrammar}, computed by the shared MPC evaluator: $R(x,\tau)=\frac{1}{H}\sum_{t=1}^{H}\bigl(2\,v_t\!\cdot\!\hat{x}+2\,\hat{u}_t\!\cdot\!\hat{y}-2\,\hat{d}_t\!\cdot\!\hat{x}\bigr)$ with $H=128$, where $v_t$ is the base velocity, $\hat{d}_t$ and $\hat{u}_t$ are the base link's local $x$ and $y$ axes, and $\hat{x},\hat{y}$ are the world axes. 
Designs that fail to simulate or cause simulator instability score $-2$ and still count against the budget. 

\parhead{Baselines.}
\label{sec:baselines}
We compare \model{} with the Monte Carlo tree search released with RoboGrammar~\cite{zhao2020robogrammar}, GLSO~\cite{hu2023glso}, our re-implementation of a RoboMorph-style re-prompting loop~\cite{qiu2024robomorph} on the same grammar and evaluator, and a leading code agent without design-specific tools (\webapp{B}). We run the same loop with the seventeen backbones of Tab.~\ref{tab:terrain-reward}~\cite{team2025gemma3,team2026gemma,mistral2025small3,abdin2024phi,bai2025qwen3,qwen2026qwen35,qwen2025qwq,grattafiori2024llama,guo2025deepseek,agarwal2025gpt}. Unless stated otherwise, all experiments use the default hyperparameters of \webapp{G}.
Experiments run on a server with four NVIDIA RTX~PRO~6000 Blackwell GPUs.

\subsection{Robot Morphology Results}
\label{sec:results}

\parhead{\arena{} tournament.}
Tab.~\ref{tab:terrain-reward} reports the best reward of each backbone on every terrain within $500$ evaluations, while Fig.~\ref{fig:terrain-curves} shows representative anytime curves on Flat, Gap, and Stepped, and \webapp{C} gives the complete curves. \model{} produces valid designs with every backbone across all twelve terrains, demonstrating robustness to model and provider choice. Opus~4.8 ranks among the top two on half of the terrains. Open-weight models also remain competitive, achieving the best reward on Gap, Stepped, Beams, and Loose Gravel without relying on frontier APIs. Although frontier models lead on more terrains, no backbone dominates the suite, and the strongest model remains terrain-dependent. One possible explanation is that robot morphology design is a niche capability unevenly represented in pretraining. Because grammar-aware tools handle validity and low-level refinement, the backbone primarily determines the high-level exploration direction, whose effectiveness varies by terrain. \model{} thus benefits from terrain-specific backbone selection rather than a universally strongest model.

\parhead{Method comparison.} Tab.~\ref{tab:method-comparison} compares method families on Flat with seed $0$, and the RoboMorph-style loop and \model{} use the same Gemma-4-31B backbone. Here \model{} runs without the gate, and \refine{} uses $10$ hill-climb rounds of $8$ neighbors instead of the default $5$ rounds of $6$, so that each iteration searches more around the incumbent. This configuration reaches $6.07$. With the default settings, the same backbone reaches $5.69$ (Tab.~\ref{tab:action-ablation}), on par with GLSO's $5.70$.
Unlike GLSO, the standard \model{} requires no offline data collection or VAE pretraining, and its wall-clock time is roughly $18\times$ shorter than GLSO's setup-inclusive time. Compared with our RoboMorph-style loop under the same backbone, its zero-token grammar operators reduce LLM usage from about $1{,}590$ to $93$ tokens per simulation, roughly $17\times$ fewer. Codex reaches only $4.32$ here, suggesting that general coding ability alone is insufficient without task-specific tools for validity enforcement and structured design search. \model{} further improves traceability by recording each hypothesis, typed action, and outcome in an auditable optimization log $\mathcal{O}$; \webapp{F} provides log examples.

\begin{table}[t]
\centering
\small
\setlength{\tabcolsep}{3pt}
\renewcommand{\arraystretch}{1.05}
\begin{tabular*}{\columnwidth}{@{\extracolsep{\fill}}lcccc@{}}
\toprule
Method & Policy & Reward $\uparrow$ & Time $\downarrow$ & Tok/sim $\downarrow$ \\
\midrule
Code agent & Codex & 4.32 & ${\sim}2.5$\,h & $293$ \\
RoboMorph-style & Gemma-4 & 4.73 & \textbf{${\sim}$2.0\,h} & $1{,}590$ \\
RoboGrammar & -- & 5.11 & ${\sim}2.3$\,h & \textbf{0} \\
GLSO & -- & 5.70 & ${\sim}36.1$\,h & \textbf{0} \\
\model{} (ours) & Gemma-4 & \textbf{6.07} & \textbf{${\sim}$2.0\,h} & $93$ \\
\bottomrule
\end{tabular*}
\caption{\textbf{Method comparison on Flat.} Best reward, runtime, and token usage under a $500$-evaluation budget. GLSO's runtime includes its offline setup.}
\label{tab:method-comparison}
\end{table}

\parhead{Experience-gated acceleration.} Using evaluations from completed runs, we train a terrain-conditioned ensemble value model $V_\theta$ (Sec.~\ref{sec:method-experience}) to filter low-value candidates before simulation. On Flat with Gemma-4-31B (seed $0$), the gated run reaches $6.01$ after $50$ evaluations, compared with $5.45$ for the matched ungated run, a gain of $0.56$ (Fig.~\ref{fig:gate-ablation}). It also achieves $99.0\%$ of the full-budget reward ($6.07$ at $500$ evaluations) using only one-tenth of the evaluation budget, substantially improving sample efficiency.

\parhead{Ablations.} Tab.~\ref{tab:action-ablation} removes typed actions on Flat with Gemma-4-31B (seed $0$, gate disabled). Removing an action takes it off the LLM's menu and disables the matching part of the local search: without \refine{} no local search runs, and without \recomb{} the local search no longer uses graft, so these are compound removals. Removing \refine{} causes the largest drop, from $5.69$ to $4.29$; removing \recomb{} lowers reward to $5.14$; and \craft{} alone reaches $4.00$. Local refinement is thus the most critical component, and recombination contributes. We did not run a variant without \craft{}, the only action that can seed an empty archive, so its separate contribution is not measured. Non-LLM controllers with the same tools, a fixed \craft{}$\to$\refine{}$\to$\recomb{} cycle, a stagnation heuristic, and uniform random selection, reach $5.09$, $5.06$, and $5.47$ on the controlled setting, with $\Delta$ computed from unrounded rewards.

\begin{figure}[t]
\centering
\includegraphics[width=1\columnwidth]{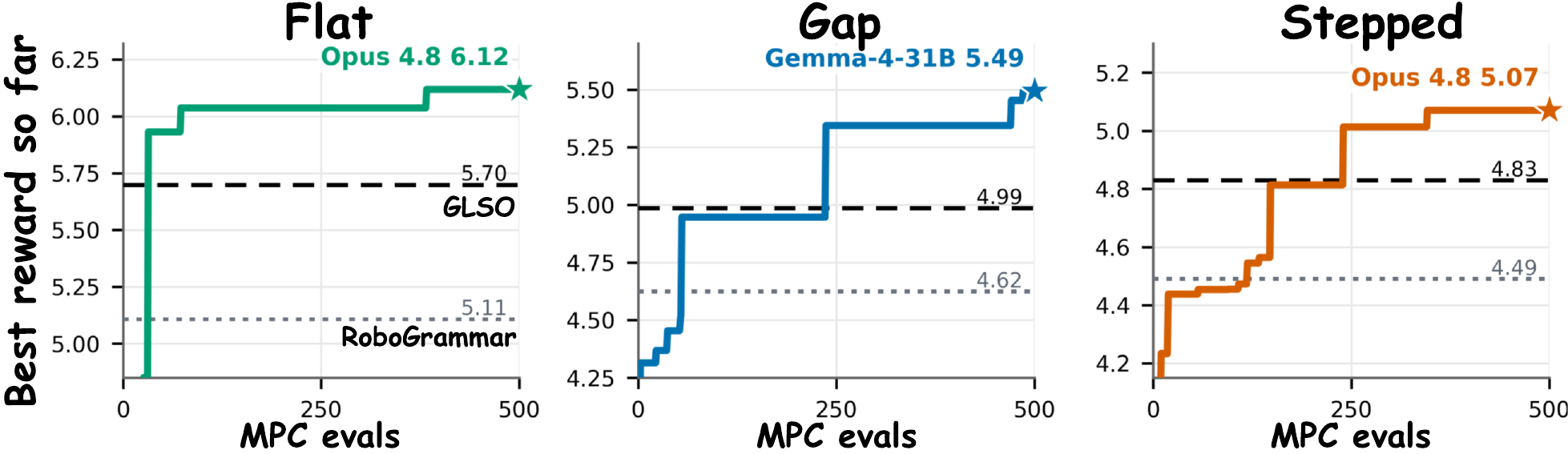}
\caption{\textbf{Anytime performance.}
Best reward versus MPC evaluations on Flat, Gap, and Stepped terrains.}
\label{fig:terrain-curves}

\vspace{4pt}
\begin{minipage}[b]{0.52\columnwidth}\centering
  \includegraphics[width=\linewidth]{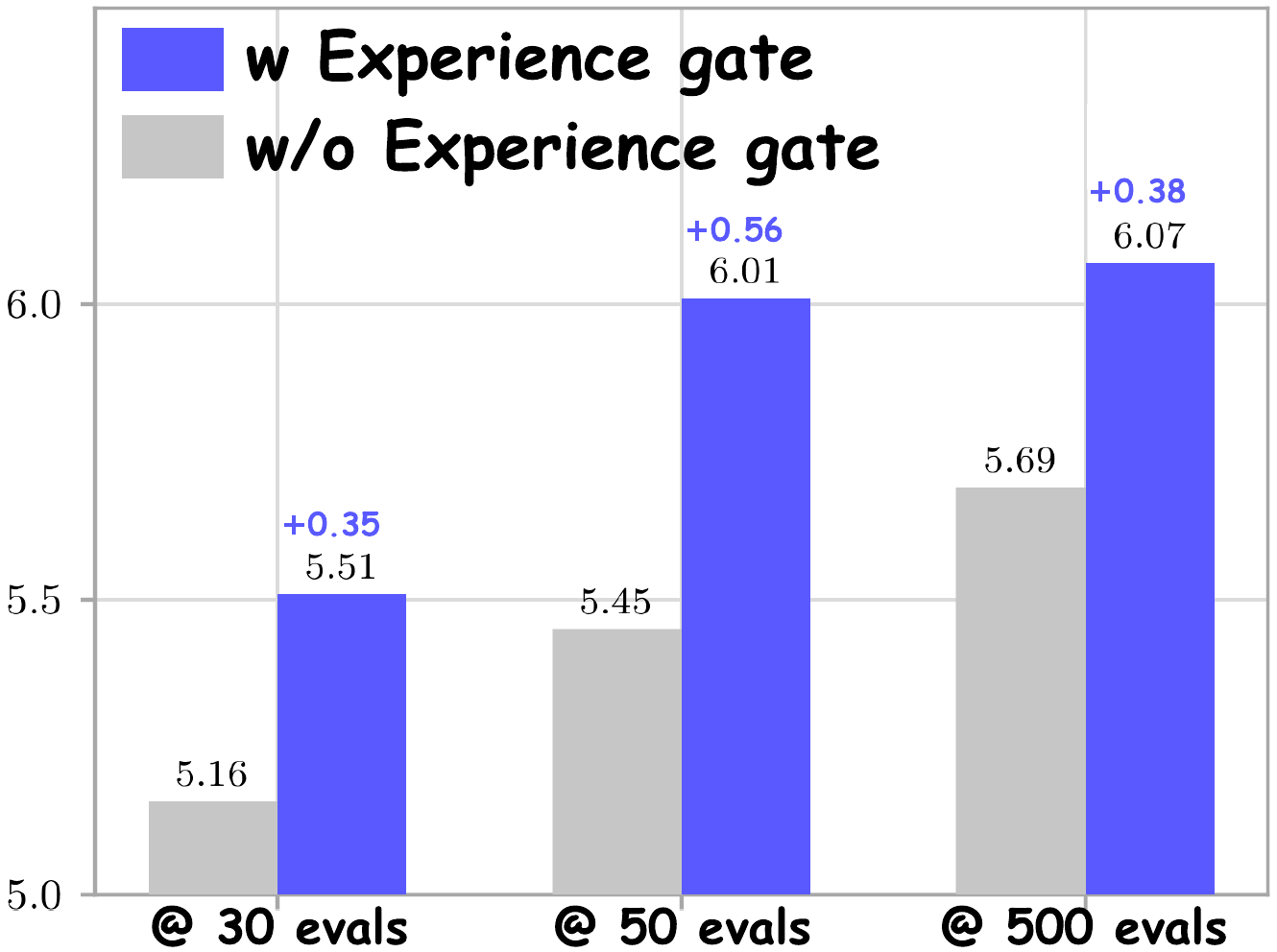}
  \captionof{figure}{\textbf{Experience gate ablation on Flat.} Best reward with and without the gate at $30$, $50$, and $500$ evaluations.}
  \label{fig:gate-ablation}
\end{minipage}\hfill
\begin{minipage}[b]{0.46\columnwidth}\centering
  \small
  \setlength{\tabcolsep}{3pt}
  \begin{tabular}{@{}lrr@{}}
  \toprule
  Variant & Best & $\Delta$ \\
  \midrule
  Full & 5.69 & --- \\
  $-$\,\refine{} & 4.29 & $-1.40$ \\
  $-$\,\recomb{} & 5.14 & $-0.55$ \\
  \craft{} only & 4.00 & $-1.69$ \\
  \midrule
  Fixed cycle & 5.09 & $-0.60$ \\
  Stagnation & 5.06 & $-0.62$ \\
  Random & 5.47 & $-0.22$ \\
  \bottomrule
  \end{tabular}
  \captionof{table}{\textbf{Ablations on Flat.} Best reward with $500$ evaluations. The bottom rows are non-LLM controllers.}
  \label{tab:action-ablation}
\end{minipage}
\end{figure}

\parhead{Domain-agnostic instantiation.}\label{sec:generality}
With only the domain objects replaced, namely the construction language, feasibility operator, action realizers, feature map, and evaluator, the same loop matches GB-GA~\cite{jensen2019graphga} on PMO molecular rediscovery~\cite{gao2022pmo} and raises the Celecoxib top-1 score from $0.45$ to $0.50$. On EvoGym~\cite{bhatia2021evogym}, it reaches $2.28$ against $1.68$ for a genetic-algorithm baseline (\webapp{A}).

\section{Conclusion and Future Work}
\label{sec:limitations}

We presented \model{}, a model-agnostic framework that separates strategic reasoning from low-level design operations, together with \arena{}, a controlled benchmark for grammar-constrained robot morphology design. \model{} combines LLM-guided hypotheses and typed actions with grammar-aware tools for validity, local search, and evaluation. Across twelve terrains, it produces competitive designs with diverse backbones, matches or exceeds strong baselines at a fraction of their setup time and token usage, and outperforms same-tool non-LLM controllers in a matched single-seed comparison. Instantiations on PMO and EvoGym show its portability beyond robot morphology.

Tab.~\ref{tab:terrain-reward} shows that no backbone dominates the suite, and the strongest model remains terrain-dependent. We hypothesize that this variation reflects limited specialization for design, because expert design knowledge and optimization traces are scarce and unevenly represented in pretraining. Future work will train design foundation models on optimization logs $\mathcal{O}$ and couple them with \model{} for stronger hypothesis formation and more reliable action selection.
 
\section*{Acknowledgments}
We thank the anonymous reviewers, area chairs, and senior program committee members for their insightful suggestions. This work is supported in part by NSF awards IIS-2132972 and CCF-2309866, an Amazon Research Award, and an NVIDIA Academic Award.

\bibliography{aaai2027}
 
\appendix
\section{Cross-Domain Instantiations}
\label{sec:appendix-domains}

The main paper instantiates and evaluates \model{} in depth on RoboGrammar robot morphology design (Sec.~\ref{sec:instantiation-robot}).
This appendix shows that the same agent ports to two further design domains, molecular optimization (PMO) and soft-robot co-design (EvoGym), without touching the search machinery: we first state the abstract-then-instantiate pattern that makes this possible, then report each instantiation in turn.

\subsection{From Generic Tools to Domains}
\label{sec:method-instantiate}

\model{} is defined once and instantiated per domain, so its generality is literal rather than rhetorical. Every tool group is a typed operator over the task tuple $(\mathcal{L},\mathcal{C},E,B,\tau)$, and a new design domain is added by supplying only five domain objects
\begin{equation}
\mathcal{D}_{\mathrm{dom}} \;=\; \bigl(\mathcal{L},\, \Pi_{\mathcal{C}},\, \Psi,\, \phi,\, E\bigr),
\label{eq:plugin}
\end{equation}
a construction language, a feasibility projection with repair, action realizers $\Psi=\{\Psi_a\}$ together with the edit neighborhood $\mathcal{N}$ they search, a feature map, and an evaluator, while everything above this line (the policy loop, the typed action set $\{\craft,\refine,\recomb\}$, the archive logic, the gate rule, and the prompt structure) is reused verbatim. Porting to a new domain thus implements five functions and touches none of the search machinery.

Across both instantiations reported below, \model{} reaches performance competitive with, and on some targets exceeding, mature domain-specialized optimizers (a matched-budget GB-GA graph genetic algorithm on molecular rediscovery, and a genetic-algorithm baseline on EvoGym), with the agent held fixed; we present these as evidence of portability rather than per-domain state-of-the-art claims.
Tab.~\ref{tab:abstract-instantiate} states, for each tool group, its domain-generic role and its realization in all three domains.

\begin{table*}[t]
\centering\small
\setlength{\tabcolsep}{4pt}
\renewcommand{\arraystretch}{1.15}
\begin{tabular}{@{}p{0.20\textwidth}p{0.25\textwidth}p{0.26\textwidth}p{0.21\textwidth}@{}}
\toprule
\textbf{Tool group (generic role)} & \textbf{Robot morphology (RoboGrammar)} & \textbf{Molecular optimization (PMO)} & \textbf{Soft-robot co-design (EvoGym)} \\
\midrule
\textbf{Language} $\mathcal{L}$ & Grammar rule sequences & Fragment-grammar assembly & $5{\times}5$ voxel-material grids \\
\textbf{Validity/repair} $\Pi_{\mathcal{C}}$ & Prefix-legal grammar replay; greedy completion & RDKit sanitization; fragment-level repair & Connectivity check; must contain an actuator \\
\textbf{Realization} $\Psi_a$ & \craft{} writes a body plan; \refine{}/\recomb{} edit/splice limb--joint motifs & \craft{} composes fragments; \refine{}/\recomb{} mutate/cross scaffolds & \craft{} samples a body; \refine{}/\recomb{} edit/splice voxel grids \\
\textbf{Local search} $\mathcal{N}$ & Regrow / point on grammar state ($\mathrm{graft}$ realizes \recomb{}) & Fragment swaps and atom/bond edits & Voxel-material flips preserving connectivity \\
\textbf{Evaluation} $E$ & MPC controller reward on terrain $\tau$ & Property-oracle score (PMO) & Task reward of a PPO controller trained for a fixed step budget \\
\textbf{Features} $\phi$ & Rule-usage histogram + structural stats & Morgan fingerprint + descriptors & Voxel-material histogram + size / symmetry \\
\bottomrule
\end{tabular}
\caption{\textbf{Abstract-then-instantiate across three domains.} A new domain supplies only $(\mathcal{L},\Pi_{\mathcal{C}},\Psi,\phi,E)$; the agent loop, typed actions, gate rule and prompts are shared.}
\label{tab:abstract-instantiate}
\end{table*}

\subsection{Molecular Optimization (PMO)}
\label{sec:appendix-pmo}
\begin{figure}[htb]
\centering
\includegraphics[width=\columnwidth]{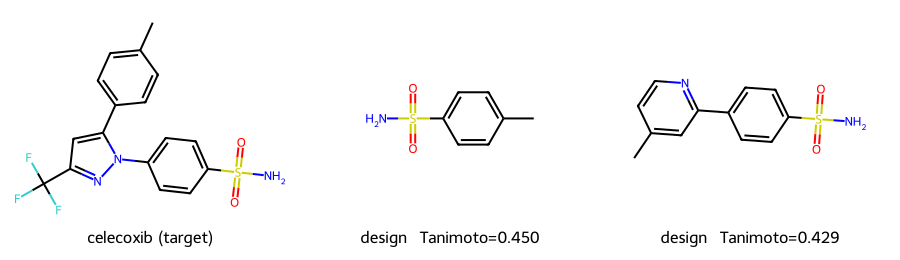}\\[2pt]
\includegraphics[width=\columnwidth]{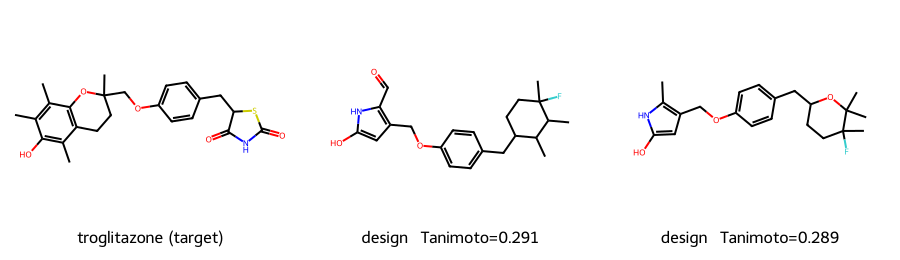}
\caption{\textbf{PMO demonstration.} Target drug (left) and molecules designed by \model{} (right), with Tanimoto similarity.}
\label{fig:mol}
\end{figure}

We instantiate the interface on molecular optimization, a construction-grammar design problem with an expensive property oracle standardized by PMO~\cite{gao2022pmo}.
Only the domain objects change: \craft{} assembles a molecule from fragments, \refine{} and \recomb{} become valence-correct GraphGA-style mutation and crossover, $\Pi_{\mathcal{C}}$ is RDKit sanitization, and $E$ is a Tanimoto rediscovery oracle.
Tab.~\ref{tab:pmo} reports two standard rediscovery targets at a matched budget of $500$ oracle calls over $5$ seeds, against a faithful GB-GA graph genetic algorithm~\cite{jensen2019graphga} with mature valence-correct operators (the molecular analog of the RoboGrammar and GLSO non-LLM search baselines).
Two findings mirror the robot setting.
First, with the tools held fixed, swapping in the LLM strategic controller improves over a heuristic controller on both targets (Celecoxib $0.398$ vs.\ $0.368$ mean; Troglitazone $0.275$ vs.\ $0.270$), so the controller contributes beyond the operators alone.
Second, at equal budget the general framework is competitive with a mature domain-specialized baseline: \model{} matches GB-GA overall and exceeds it on Celecoxib (top-1 $0.500$ vs.\ $0.450$), while GB-GA keeps a slight edge on Troglitazone.
Both clear the random-assembly floor by a wide margin.
Fig.~\ref{fig:mol} shows the target and rediscovered molecules; the agent recovers the key pharmacophore (e.g.\ the sulfonamide--aryl motif of Celecoxib) with deliberately simple operators.

\begin{table*}[t]
\centering
\footnotesize
\setlength{\tabcolsep}{4pt}
\begin{tabular}{@{}lcc@{}}
\toprule
Method (500 calls, 5 seeds; mean\,/\,top-1) & Celecoxib & Troglitazone \\
\midrule
Random assembly & 0.259 / 0.289 & 0.168 / 0.177 \\
GB-GA (graph search)~\cite{jensen2019graphga} & 0.387 / 0.450 & \textbf{0.290} / \textbf{0.321} \\
\midrule
\model{}, heuristic controller & 0.368 / 0.457 & 0.270 / 0.297 \\
\model{}, LLM controller (Opus~4.8) & \textbf{0.398} / \textbf{0.500} & 0.275 / 0.304 \\
\bottomrule
\end{tabular}
\caption{\textbf{Molecular rediscovery transfer} (Tanimoto to target, 5-seed mean\,/\,top-1; higher is better). A portability probe at a matched budget, not a molecular-SOTA claim.}
\label{tab:pmo}
\end{table*}

\subsection{Soft-Robot Co-Design (EvoGym)}
\label{sec:appendix-evogym}
We instantiate the interface on Evolution Gym (EvoGym)~\cite{bhatia2021evogym}, a soft-robot co-design benchmark in which morphology and control must be optimized jointly.
A design is a $5{\times}5$ grid of voxel materials, where each cell is empty, a rigid voxel, a soft (deformable) voxel, or a horizontal/vertical actuator; the actuators periodically expand and contract, so a body locomotes only if its material layout converts actuation into useful ground contact.
We evaluate on the ObstacleTraverser locomotion task: forward locomotion across uneven terrain with periodic raised obstacles that the body must climb over: the setting where morphology, not just control, decides success.

Only the five domain objects of Eq.~\eqref{eq:plugin} change; the policy loop, the typed action set $\{\craft,\refine,\recomb\}$, the archive, the gate, and the prompts are reused verbatim.
The realizers become voxel operators: \craft{} samples a valid body, \refine{} flips a few voxel materials of an elite, and \recomb{} splices two elite grids; the feasibility projection $\Pi_{\mathcal{C}}$ enforces that a body is connected and contains at least one actuator, and the feature map $\phi$ is the voxel-material histogram together with body size, actuator count, and left--right symmetry.
Evaluation is the co-design objective itself: for every proposed body an inner PPO controller is trained from scratch for a fixed budget of $128\mathrm{k}$ environment steps, and the body is scored by the task reward that its trained controller attains.
The outer morphology search (random search, a genetic algorithm, or \model{}) is in turn given an identical budget of $50$ body evaluations, so all methods incur the same total simulation cost; we report a single representative seed (seed~$0$).

\begin{figure}[htb]
\centering
\includegraphics[width=\columnwidth]{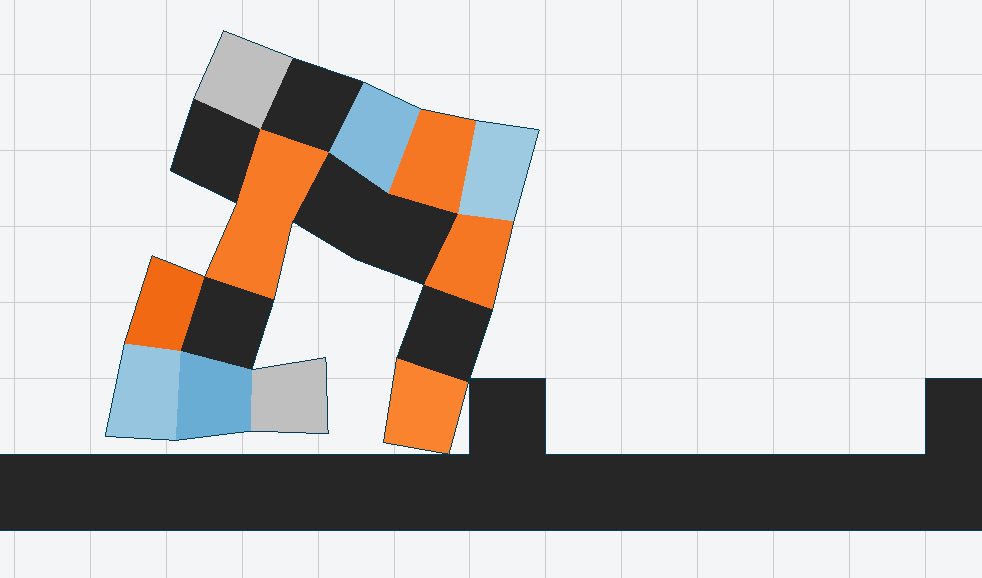}
\caption{\textbf{EvoGym \textsc{ObstacleTraverser}.} A \model{}-designed $5{\times}5$ voxel robot mid-traversal: rigid (black), soft (grey), horizontal (orange) and vertical (blue) actuators.}
\label{fig:evogym}
\end{figure}

Fig.~\ref{fig:evogym} shows a frame from a trained-controller rollout of a \model{}-designed body: the soft robot rears up and plants a front actuated limb to climb a raised obstacle while moving rightward across the terrain.
Tab.~\ref{tab:evogym} compares three outer searches under these matched inner and outer budgets.
\model{} reaches $2.28$ and exceeds the genetic-algorithm baseline ($1.68$) on this morphology-sensitive traversal task.
We read the margin over the genetic algorithm as portability rather than as an EvoGym result in its own right: the agent transfers to a construction language and an evaluator it was never designed for, with no domain-specific tuning of the search.

\begin{table}[htb]
\centering
\footnotesize
\setlength{\tabcolsep}{5pt}
\begin{tabular}{@{}lc@{}}
\toprule
Method (fixed inner PPO budget) & ObstacleTraverser \\
\midrule
Random search & 1.61 \\
Genetic algorithm & 1.68 \\
\model{} (Gemma-4-31B) & \textbf{2.28} \\
\bottomrule
\end{tabular}
\caption{\textbf{EvoGym soft-robot co-design} on \textsc{ObstacleTraverser} (best task reward, seed~$0$, matched inner PPO and outer evaluation budgets).}
\label{tab:evogym}
\end{table}

 \section{Backbone Models and Search Baselines}
\label{sec:appendix-models}
Tab.~\ref{tab:model-roster} lists the full identifier and parameter scale of every backbone
that appears as a column in the main terrain-by-method reward grid
(Tab.~\ref{tab:terrain-reward}). We evaluate seven frontier API agents and ten open-weight
agents under one shared \model{} loop, alongside the two non-LLM search baselines. Parameter
counts for the API models are not publicly disclosed by their providers; for mixture-of-experts
open models we report total parameters with the active-parameter count in parentheses. All
open-weight models are the instruction-tuned checkpoints, served locally under identical
decoding settings; \textsc{Llama-3.3-70B} is served in 4-bit AWQ quantization.

\paragraph{Search baselines.}
All baselines are scored by the shared evaluator; Tab.~\ref{tab:method-comparison} reports wall-clock time and LLM tokens per simulation for each.
\emph{GLSO} runs the authors' released three-stage pipeline: sampling $500{,}000$ grammar-valid designs, training the junction-tree graph VAE ($28$-dimensional latent), and Bayesian optimization in the latent space with expected improvement and $50$ random initial points. The two offline stages dominate its setup-inclusive time; the online optimization takes roughly six hours per terrain.
\emph{RoboGrammar} is the Monte-Carlo tree search shipped with the RoboGrammar release (maximum depth $25$, one simulator call per search iteration), not the authors' learned graph-heuristic search, which needs offline training.
\emph{RoboMorph-style} is our re-implementation of RoboMorph on our design language and evaluator, since no implementation was available to us: each generation issues $32$ independent LLM proposals, each conditioned on the current top-$3$ elites and returning one design; every proposal is repaired once for legality and simulated, with no local search, gate, or deduplication, so each proposal costs one evaluation and one prompt.
The \emph{code agent} is Codex~\cite{openai2025codex}, an off-the-shelf coding agent confined to a sandbox that contains only a task statement and a script that submits a design and returns its reward; the evaluator, budget counter, and log run outside the sandbox. Its result characterizes this agent in this setup, not coding agents in general.

\begin{table*}[t]
\centering
\footnotesize
\setlength{\tabcolsep}{6pt}
\renewcommand{\arraystretch}{1.12}
\begin{tabular}{@{}llll@{}}
\toprule
Label (Tab.~\ref{tab:terrain-reward}) & Full model identifier & Parameters & Developer \\
\midrule
\multicolumn{4}{@{}l}{Frontier API agents} \\
Gemini 3.5 & \texttt{gemini-3.5-flash} & undisclosed & Google DeepMind \\
Gemini 3.1 & \texttt{gemini-3.1-pro-preview} & undisclosed & Google DeepMind \\
GPT-5.6 & \texttt{gpt-5.6-terra} & undisclosed & OpenAI \\
GPT-5.5 & \texttt{gpt-5.5} & undisclosed & OpenAI \\
Fable 5 & \texttt{claude-fable-5} & undisclosed & Anthropic \\
Opus 4.8 & \texttt{claude-opus-4-8} & undisclosed & Anthropic \\
Grok 4.3 & \texttt{grok-4.3} & undisclosed & xAI \\
\midrule
\multicolumn{4}{@{}l}{Open-weight agents} \\
Gemma-4 & \texttt{gemma-4-31b-it} & 31B & Google \\
Gemma-3 & \texttt{gemma-3-27b-it} & 27B & Google \\
Mistral & \texttt{Mistral-Small-24B-Instruct-2501} & 24B & Mistral AI \\
Phi-4 & \texttt{phi-4} & 14B & Microsoft \\
Qwen3-VL & \texttt{Qwen3-VL-32B-Instruct} & 32B & Alibaba \\
Qwen3.5 & \texttt{Qwen3.5-35B-A3B} & 35B (MoE, 3B active) & Alibaba \\
QwQ & \texttt{QwQ-32B} & 32B & Alibaba \\
Llama-3 & \texttt{Llama-3.3-70B-Instruct} (AWQ) & 70B & Meta \\
DeepSeek & \texttt{DeepSeek-R1-Distill-Qwen-32B} & 32B & DeepSeek \\
gpt-oss & \texttt{gpt-oss-20b} & 20B (MoE, 3.6B active) & OpenAI \\
\midrule
\multicolumn{4}{@{}l}{Non-LLM search baselines} \\
GLSO & Grammar-VAE latent space $+$ Bayesian optimization & --- & \citet{hu2023glso} \\
RoboGrammar & Graph grammar $+$ Monte Carlo tree search & --- & \citet{zhao2020robogrammar} \\
\bottomrule
\end{tabular}
\caption{\textbf{Backbones and search baselines} of Tab.~\ref{tab:terrain-reward}, with served identifier and parameter scale. API parameter counts are undisclosed; MoE models list total (active).}
\label{tab:model-roster}
\end{table*}
 \section{Per-Terrain Anytime Curves}
\label{sec:appendix-anytime}
\begin{figure*}[!t]
\centering
\includegraphics[width=\textwidth]{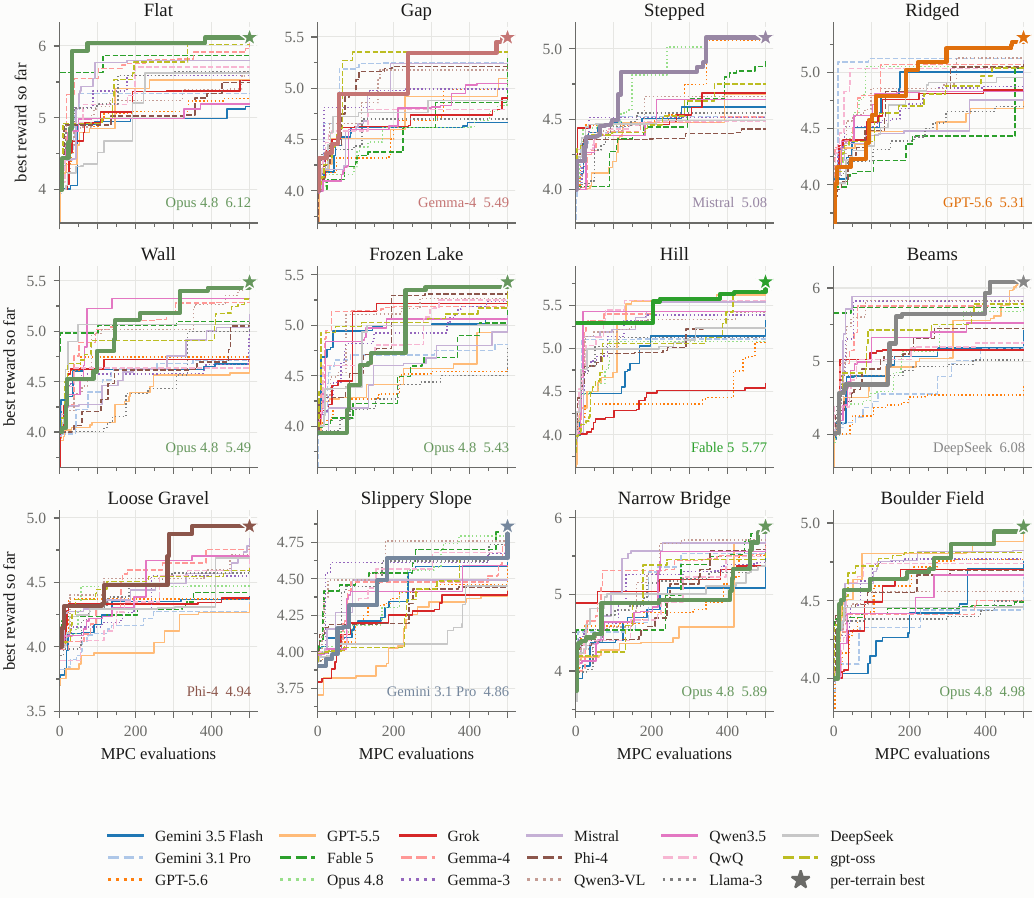}
\caption{\textbf{Anytime curves across the \arena{} suite.} Best reward so far against MPC evaluations for every backbone on each terrain, cold start, first $500$ evaluations. Axes are per-panel.}
\label{fig:all-terrain-curves}
\end{figure*}

Fig.~\ref{fig:all-terrain-curves} shows the anytime behavior behind the reward grid of Tab.~\ref{tab:terrain-reward}. Each panel is one terrain, and each curve traces the best reward a backbone has reached so far as a function of real MPC evaluations, run from an empty archive under the shared iso-budget of $500$. For each terrain and backbone we plot the single strongest run. Two patterns from the main text are visible here. Most backbones reach a competitive design within the first hundred evaluations and then improve slowly, and the ranking among models shifts from terrain to terrain rather than following one global order. In Fig.~\ref{fig:terrain-curves}, the dashed and dotted horizontal lines mark the final rewards of GLSO and RoboGrammar on each terrain. They are reference levels, not anytime trajectories of these baselines.

 \section{Per-Seed Tournament Reward}
\label{sec:appendix-tournament}
Tab.~\ref{tab:terrain-reward-std} reports the per-seed variance behind the best-reward tournament grid of Tab.~\ref{tab:terrain-reward}: the mean\,$\pm$\,std over five search seeds for every terrain and backbone. All $228$ entries therefore carry a variance estimate, and seed noise is small relative to the reward range: the per-cell standard deviation has median $0.21$ and mean $0.23$, spanning $0.01$ to $0.95$. The noise is terrain-driven, steadiest on Boulder Field and Loose Gravel (both $0.16$) and on Stepped ($0.20$) and noisiest on Beams ($0.33$), Wall ($0.31$) and Slippery Slope ($0.28$).

Comparing the two grids isolates the cost of best-of-five reporting: per cell, the maximum in Tab.~\ref{tab:terrain-reward} exceeds the per-seed mean by a median of $0.20$ (mean $0.22$, $90$th percentile $0.44$, maximum $0.67$), essentially the median seed standard deviation of $0.21$. The headline numbers therefore sit about one seed standard deviation above a typical run, which is what best-of-five selection is expected to produce. That gap is not a defect of the headline metric. Design asks for one artifact rather than an estimate of a distribution: what gets built is the single strongest morphology the budget produced, not an average run. Running five seeds per terrain and backbone is what makes the maximum in Tab.~\ref{tab:terrain-reward} meaningful, and the per-seed means reported here are best read as the spread behind that maximum rather than as a competing ranking.

Selecting the best backbone per terrain pools $85$ runs ($17$ backbones $\times$ five seeds) against five for GLSO, so Tab.~\ref{tab:terrain-reward} is not a fixed-backbone comparison. Backbone selection multiplies total compute by the number of backbones tried; the runs are independent, so in parallel the elapsed time is that of the slowest run. Per-terrain winners are consequently a soft trend rather than a strict ranking. Re-ranking by mean instead of maximum changes the winner on $7$ of $12$ terrains and the top two means are closer than the larger of their standard deviations on $11$ of $12$ terrains. Opus~4.8 is top-two on $6$ of $12$ terrains by maximum but on $3$ by mean. Best-to-worst spread of backbone means is likewise uneven: $0.58$ on both Boulder Field and Slippery Slope, where terrain difficulty rather than morphology dominates the reward, against $1.55$ on Beams, $1.10$ on Wall and $1.09$ on Flat.

Averaged over the suite the top is tight: Mistral $5.02$, Opus~4.8 $5.00$, GLSO $5.00$, Gemma-4 $4.99$ and Qwen3-VL $4.95$, against $4.68$ for the weakest backbone (Gemini 3.5) and $4.51$ for RoboGrammar. Frontier backbones average $4.79$ and open-weight backbones $4.90$ even though frontier models hold $8$ of $12$ per-terrain maxima, confirming that no capability tier dominates \arena{}. RoboGrammar falls below all seventeen backbones on the suite average and below the per-terrain best everywhere. GLSO is stronger, ranking $3$rd of the $19$ columns, so the margin of \model{} over it comes from selecting a backbone per terrain rather than from one uniformly better backbone: the per-terrain best beats GLSO on $10$ of $12$ terrains by mean and on all $12$ by the maxima of Tab.~\ref{tab:terrain-reward}, the two exceptions under the mean being Ridged (GLSO $5.07$ against GPT-5.6 $5.03$) and Beams (GLSO $6.03$ against DeepSeek $5.99$).

\begin{table*}[t]
\centering
\scriptsize
\setlength{\tabcolsep}{1.2pt}
\renewcommand{\arraystretch}{1.1}
\begin{tabular*}{\textwidth}{@{\extracolsep{\fill}}lccccccccc@{}}
\toprule
& \multicolumn{7}{c}{Frontier API agents} & \multicolumn{2}{c}{Search baselines} \\
\cmidrule(lr){2-8}\cmidrule(lr){9-10}
Terrain & \rotatebox{90}{Gemini 3.5} & \rotatebox{90}{Gemini 3.1} & \rotatebox{90}{GPT-5.6} & \rotatebox{90}{GPT-5.5} & \rotatebox{90}{Fable 5} & \rotatebox{90}{Opus 4.8} & \rotatebox{90}{Grok 4.3} & \rotatebox{90}{GLSO} & \rotatebox{90}{RoboGrammar} \\
\midrule
Flat & 5.12$\pm$0.03 & 5.15$\pm$0.19 & 4.81$\pm$0.46 & 5.35$\pm$0.17 & 5.77$\pm$0.07 & \underline{5.81}$\pm$0.19 & 5.14$\pm$0.38 & 5.59$\pm$0.11 & 4.87$\pm$0.24 \\
Gap & 4.30$\pm$0.36 & \underline{5.22}$\pm$0.03 & 4.55$\pm$0.44 & 4.84$\pm$0.26 & 4.95$\pm$0.35 & 4.63$\pm$0.49 & 4.74$\pm$0.17 & 4.59$\pm$0.40 & 4.49$\pm$0.13 \\
Stepped & 4.52$\pm$0.07 & 4.06$\pm$0.46 & \underline{4.84}$\pm$0.22 & 4.21$\pm$0.47 & 4.48$\pm$0.44 & \textbf{4.89}$\pm$0.18 & 4.39$\pm$0.30 & 4.78$\pm$0.05 & 4.11$\pm$0.38 \\
Ridged & 4.87$\pm$0.13 & 4.93$\pm$0.19 & \underline{5.03}$\pm$0.28 & 4.77$\pm$0.03 & 4.91$\pm$0.19 & 4.92$\pm$0.16 & 4.74$\pm$0.10 & \textbf{5.07}$\pm$0.04 & 4.39$\pm$0.24 \\
Wall & 4.19$\pm$0.49 & 4.47$\pm$0.34 & 4.55$\pm$0.19 & 4.23$\pm$0.48 & 4.60$\pm$0.49 & 5.07$\pm$0.23 & 4.24$\pm$0.48 & 4.88$\pm$0.49 & 4.45$\pm$0.11 \\
Frozen Lake & 5.02$\pm$0.04 & 4.57$\pm$0.24 & 4.36$\pm$0.23 & 4.90$\pm$0.13 & 5.10$\pm$0.07 & 5.06$\pm$0.21 & \underline{5.18}$\pm$0.03 & 4.98$\pm$0.33 & 4.31$\pm$0.32 \\
Hill & 4.95$\pm$0.37 & 5.01$\pm$0.10 & 4.80$\pm$0.27 & 5.19$\pm$0.43 & \underline{5.43}$\pm$0.34 & 5.04$\pm$0.04 & 4.51$\pm$0.08 & 5.24$\pm$0.34 & 4.67$\pm$0.40 \\
Beams & 4.97$\pm$0.44 & 4.97$\pm$0.30 & 4.44$\pm$0.25 & 5.66$\pm$0.41 & 5.31$\pm$0.43 & 5.25$\pm$0.47 & 5.12$\pm$0.03 & \textbf{6.03}$\pm$0.03 & 5.12$\pm$0.25 \\
Loose Gravel & 4.37$\pm$0.02 & 4.16$\pm$0.19 & 4.11$\pm$0.26 & 4.22$\pm$0.11 & 4.31$\pm$0.11 & 4.40$\pm$0.07 & 4.25$\pm$0.13 & 4.63$\pm$0.13 & 4.32$\pm$0.03 \\
Slippery Slope & 4.40$\pm$0.21 & 4.37$\pm$0.49 & \underline{4.46}$\pm$0.13 & 4.37$\pm$0.05 & 4.45$\pm$0.38 & 4.43$\pm$0.39 & 4.27$\pm$0.14 & 4.43$\pm$0.18 & 4.34$\pm$0.02 \\
Narrow Bridge & 5.07$\pm$0.40 & 5.43$\pm$0.33 & \underline{5.78}$\pm$0.08 & 5.31$\pm$0.36 & 5.68$\pm$0.19 & \textbf{5.85}$\pm$0.04 & 5.39$\pm$0.03 & 5.20$\pm$0.43 & 4.82$\pm$0.39 \\
Boulder Field & 4.38$\pm$0.37 & 4.15$\pm$0.50 & 4.57$\pm$0.20 & \textbf{4.73}$\pm$0.20 & 4.26$\pm$0.23 & 4.68$\pm$0.30 & 4.61$\pm$0.09 & 4.54$\pm$0.22 & 4.27$\pm$0.14 \\
\bottomrule
\end{tabular*}

\vspace{2pt}

\begin{tabular*}{\textwidth}{@{\extracolsep{\fill}}lcccccccccc@{}}
\toprule
& \multicolumn{10}{c}{Open-weight agents} \\
\cmidrule(lr){2-11}
Terrain & \rotatebox{90}{Gemma-4} & \rotatebox{90}{Gemma-3} & \rotatebox{90}{Mistral} & \rotatebox{90}{Phi-4} & \rotatebox{90}{Qwen3-VL} & \rotatebox{90}{Qwen3.5} & \rotatebox{90}{QwQ} & \rotatebox{90}{Llama-3} & \rotatebox{90}{DeepSeek} & \rotatebox{90}{gpt-oss} \\
\midrule
Flat & \textbf{5.90}$\pm$0.17 & 5.16$\pm$0.50 & 5.58$\pm$0.20 & 5.45$\pm$0.07 & 5.52$\pm$0.20 & 5.10$\pm$0.09 & 5.60$\pm$0.09 & 5.30$\pm$0.30 & 5.41$\pm$0.19 & 5.70$\pm$0.32 \\
Gap & \textbf{5.25}$\pm$0.19 & 4.81$\pm$0.24 & 5.07$\pm$0.13 & 4.79$\pm$0.21 & 4.95$\pm$0.25 & 4.96$\pm$0.20 & 4.61$\pm$0.23 & 4.65$\pm$0.07 & 4.84$\pm$0.05 & 5.12$\pm$0.32 \\
Stepped & 4.40$\pm$0.13 & 4.43$\pm$0.17 & 4.70$\pm$0.20 & 4.38$\pm$0.10 & 4.59$\pm$0.13 & 4.52$\pm$0.16 & 4.48$\pm$0.01 & 4.44$\pm$0.15 & 4.46$\pm$0.03 & 4.65$\pm$0.10 \\
Ridged & 4.64$\pm$0.43 & 4.34$\pm$0.47 & 4.74$\pm$0.36 & 4.78$\pm$0.33 & 4.74$\pm$0.39 & 4.65$\pm$0.18 & 4.63$\pm$0.40 & 4.55$\pm$0.16 & 4.88$\pm$0.09 & 4.76$\pm$0.28 \\
Wall & 4.95$\pm$0.34 & 4.89$\pm$0.20 & 5.05$\pm$0.11 & 4.87$\pm$0.21 & 4.98$\pm$0.45 & \textbf{5.27}$\pm$0.06 & 4.17$\pm$0.47 & 4.91$\pm$0.20 & 4.85$\pm$0.22 & \underline{5.09}$\pm$0.29 \\
Frozen Lake & 4.84$\pm$0.35 & 5.15$\pm$0.11 & 4.91$\pm$0.18 & 4.99$\pm$0.42 & 5.11$\pm$0.08 & 4.87$\pm$0.19 & \textbf{5.20}$\pm$0.05 & 4.63$\pm$0.16 & 4.97$\pm$0.02 & 4.67$\pm$0.95 \\
Hill & 5.37$\pm$0.11 & 5.21$\pm$0.26 & 5.21$\pm$0.27 & 5.00$\pm$0.23 & 5.13$\pm$0.28 & 5.28$\pm$0.22 & \textbf{5.49}$\pm$0.12 & 4.95$\pm$0.19 & 5.01$\pm$0.27 & 5.13$\pm$0.27 \\
Beams & 5.69$\pm$0.21 & 5.47$\pm$0.38 & 5.51$\pm$0.33 & 5.17$\pm$0.34 & 5.60$\pm$0.41 & 5.36$\pm$0.33 & 5.01$\pm$0.29 & 4.85$\pm$0.36 & \underline{5.99}$\pm$0.18 & 5.44$\pm$0.37 \\
Loose Gravel & 4.54$\pm$0.25 & 4.23$\pm$0.32 & \underline{4.82}$\pm$0.04 & \textbf{4.83}$\pm$0.17 & 4.33$\pm$0.45 & 4.65$\pm$0.09 & 4.43$\pm$0.34 & 4.53$\pm$0.06 & 4.63$\pm$0.06 & 4.58$\pm$0.05\\
Slippery Slope & 4.39$\pm$0.39 & 4.43$\pm$0.24 & 4.40$\pm$0.09 & 4.22$\pm$0.22 & 4.41$\pm$0.35 & 4.25$\pm$0.34 & 4.44$\pm$0.24 & \textbf{4.54}$\pm$0.19 & 3.96$\pm$0.49 & 4.30$\pm$0.35 \\
Narrow Bridge & 5.39$\pm$0.32 & 5.38$\pm$0.05 & 5.51$\pm$0.32 & 5.52$\pm$0.07 & 5.48$\pm$0.23 & 5.55$\pm$0.02 & 5.18$\pm$0.43 & 5.45$\pm$0.21 & 5.34$\pm$0.07 & 5.17$\pm$0.39 \\
Boulder Field & 4.46$\pm$0.08 & 4.66$\pm$0.11 & \underline{4.71}$\pm$0.15 & 4.69$\pm$0.02 & 4.52$\pm$0.07 & 4.58$\pm$0.10 & 4.67$\pm$0.12 & 4.49$\pm$0.02 & 4.44$\pm$0.03 & 4.71$\pm$0.13 \\
\bottomrule
\end{tabular*}
\caption{\textbf{Per-seed reward across the terrain-by-method grid.} Mean\,$\pm$\,std over five seeds at $500$ evaluations; per-terrain best in \textbf{bold}, second \underline{underlined}, ranked on the mean. Tab.~\ref{tab:terrain-reward} reports the maxima over the same seeds.}
\label{tab:terrain-reward-std}
\end{table*}
 \section{Operator Implementation Details}
\label{sec:appendix-method-details}
Eqs.~\eqref{eq:neighborhood}--\eqref{eq:recomb} define the edit operators; this section fixes the sampling choices used in the reported RoboGrammar runs, so the loop can be reproduced from the paper alone. Numeric settings ($T_{\max}$, the number of \refine{} neighbors per round, the number of rounds, the elite-archive size $K$, and the gate parameters) are listed in Tab.~\ref{tab:hparams}.

\paragraph{From a decision to evaluated candidates.}
Each LLM decision $(\eta_i,a_i,\theta_i)$ yields at most one anchor candidate. For \craft{} it is the rule sequence supplied in $\theta_i$, after repair; for \refine{} the executor re-anchors on the archive entry named in $\theta_i$, falling back to the incumbent when the index is invalid; for \recomb{} it grafts the donor elite named in $\theta_i$ onto the named parent, and an invalid pair produces no candidate. The anchor is evaluated first, and an anchor already in the evaluation cache costs no budget. An automatic local search, the \refine{} hill climb whose settings Tab.~\ref{tab:hparams} lists, then starts from the incumbent, or from the anchor if its reward is within $0.2$ of the incumbent's. The search runs in rounds. Each round draws $n_{\mathrm{nb}}$ neighbors of its current point with the regrow and point edits of $\mathcal{N}$ and the graft edit of $\mathcal{X}$, evaluates them, and moves to the best of them. The first round is always kept, and the search stops when a round's best reward does not exceed the previous round's, after \texttt{ls-rounds} rounds, or when the iteration's allowance is used. The allowance is $\max\bigl(n_{\mathrm{nb}},\lfloor (B-q_{i})/(N-i+1)\rfloor\bigr)$ evaluations, the remaining budget spread over the remaining iterations, where $q_{i}$ counts the evaluations charged before iteration~$i$ and $N$ is the iteration cap (Tab.~\ref{tab:hparams}). The budget counter is updated after every evaluation. In terms of Eq.~\eqref{eq:candidate-pool} and Algorithm~\ref{alg:designagent}, the candidates of iteration~$i$ are therefore produced in stages, the anchor first and then one batch per round, each batch conditioned on the outcome of the previous round. Every action, \craft{} included, is followed by \refine{}- and \recomb{}-type edits. The typed action determines the anchor, and the anchor redirects the search only when its reward is close to the incumbent's. The hypothesis text $\eta_i$ is not an argument of any sampler: it is stored in the log and shown in later prompts with the measured outcome. Removing \refine{} from the action set also switches the local search off, and removing \recomb{} removes graft from it, so each action ablation of Tab.~\ref{tab:action-ablation} removes a typed action and its operator together.

\paragraph{Candidate order and gate limits.}
Candidate lists are kept in generation order without the gate and in decreasing $\alpha$ with it, which fixes the ``first'' elements taken in Algorithm~\ref{alg:designagent}. In Eq.~\eqref{eq:gate}, $\delta=\infty$ gives a pure top-$n$ selection.

\paragraph{Cut point and edit choice.}
For a parent trace of length $T$ the cut point is drawn uniformly, $t\sim\mathrm{Unif}\{1,\dots,T-1\}$. Each candidate independently draws its edit uniformly from $\{\mathrm{regrow},\mathrm{point}\}$, the neighborhood $\mathcal{N}$ that realizes \refine{}; \recomb{} instead draws $\mathrm{graft}$ from $\mathcal{X}$, and becomes available whenever the archive holds at least one donor distinct from the parent.

\paragraph{Legal completion.}
Every edit ends by completing the trace. Starting from the graph state reached by the retained prefix, the sampler repeatedly draws uniformly from the rules applicable at the current state and applies one, stopping when no nonterminal remains or the length cap $T_{\max}$ is reached. Because only applicable rules are ever drawn, completion cannot leave $\mathcal{C}$; this is what makes the edits grammar-legal by construction rather than by post-hoc filtering. Grammar legality does not guarantee that the compiled robot simulates stably. Designs that fail to simulate, and rollouts whose average reward exceeds $10$, which signals simulator instability, are scored $-2$ and charged to the budget.

\paragraph{Donor selection.}
$\mathrm{graft}$ draws its donor from the top-$6$ archive entries by measured reward, excluding the parent itself, so recombination only mixes material from designs that have actually been evaluated.

\paragraph{Duplicate rejection.}
Candidates already produced in the current round, or already present in the evaluation cache, are discarded and resampled; sampling stops after $6\times$ the requested number of attempts, which bounds the cost when a neighborhood is saturated.

\paragraph{Repair of crafted traces.}
A trace proposed directly by the policy need not be legal. $\Pi_{\mathcal{C}}$ then runs a beam search over completions (beam width $8$, at most $20$ additional steps, at most $8$ candidate actions expanded per state), returning the first legal completion it finds. This search attempts repair and cannot guarantee it: the proposal is rejected when no legal completion is found within these limits.
 \section{Optimization Log}
\label{sec:appendix-optlog}
Because the policy states one hypothesis and one typed action per step, an entire run reduces to a compact, human-readable optimization log $\mathcal{O}$. Listings~\ref{lst:optlog} and~\ref{lst:optlog-search} show an excerpt from the Flat champion run (Claude Opus~4.8): the first is the context the policy is given and the hypothesis it states, the second is the action it takes and the search that follows. The run statistics below summarize the run at $500$ evaluations.

\begin{listing*}[t]
\caption{\textbf{Optimization log, context and hypothesis.} Flat champion run (Claude Opus~4.8), iteration~21 expanded: the elite archive, the truncation the policy actually sees, and the stagnation block that asks for a new topology.}
\label{lst:optlog}
\begin{lstlisting}[basicstyle=\scriptsize\ttfamily,breaklines=true]
run   task=FlatTerrainTask  policy=claude-opus-4-8  mode=agentx
cfg   ls_rounds=5  neighbors=6  archive K=8  temperature=0.5
seeds explore_seed=2 (mutation)  llm_seed=2 (proposal)  opt_seed=0 (MPC)
cost  1 llm.chat/iter = 1707 tok (1581 prompt/127 compl.); local search = 0 tok
hint  tools.vlm_terrain_hint() = "For the **FlatTerrainTask**, the optimal morphology
      is a **quadruped** with a **short, rigid body** and **long, slender legs** ...
      **hinge joints with pitch axes** at the hip and knee ..."  [abridged here; the
      stored string is 491 chars, read from a rendered side profile before the run and
      prepended to every user message]
== iter 1  spent=0   archive empty ==========================================
 llm.chat(system_iter, user) -> extract_json(reply) -> hyp "A symmetric quadruped
   with a short rigid body and multi-segment legs using pitch hinge joints ..."
   act {"type":"craft","rule_sequence":[0,1,2,3,4,5,6,7,8,9,10,11,12,13,14,15,16]}
 validate -> invalid; repair (beam 8) -> [0,1,2,3,4,5,6,7,8,9,10,14,15]; evaluate
   -> #1 r=3.9990;  deep_local_search(seed=#1)
   r1 #2-#7   best #7  4.4358 [0,1,2,3,4,5,6,7,8,9,15,18,13]   accept
   r2 #8-#13  best #10 4.2961 [0,1,2,3,4,5,6,7,8,9,10,16,18]   no gain -> stop
 record improved=true  best=4.4358  spent=13
== iter 21  spent=364   best=6.0374   stall=16 =============================
 ctx = {"best_designs":tools.get_best(k=3), "structure":tools.archive_feature_summary(k=6)}
   P = [0,1,2,3,4,12,16,1,6,18,12,7,12,5]  shared prefix of ALL 8 elites; 0 sims
   e0 6.0374 P+[2,4,16,18,5,8,9,8,8]   e1 6.0374 P+[2,4,16,18,8,9,8,8,5]
   e2 6.0374 P+[2,8,4,9,16,8,18,5,8]   e3 6.0374 P+[2,8,4,9,16,8,8,18,5]
   e4..e6 5.9919 (len 20)              e7 5.9315 P+[2,4,16,18,5,9,8,9,8]
   e0.motif effects={"body_extensions":2,"legged_bodies":2,"plain_bodies":1,
     "limb_extensions":1,"closures":4,"body_joint_choices":3,"limb_joint_choices":3,
     "limb_link_choices":3}; named_steps=0:make_robot, 1:append_body,
     2:make_body_with_legs, 3:make_body_without_legs, 4:append_limb_link,
     12:make_swing_body_joint, 16:make_swing_limb_joint, 1:append_body,
     6:end_tail, 18:make_obtuse_lift_limb_joint
 user = iter + spent/budget + hint + json.dumps(ctx)[:1400] + last 3 hypotheses
   ("do NOT repeat") + STUCK (stall>=2): "reward has not improved past 6.037 for
   16 iterations. Abandon small tweaks ... propose a STRUCTURALLY DIFFERENT topology
   (change the limb count, joint types, or body plan), or 'recombine' two elites."
   # ctx serializes to 2837 chars, so the [:1400] cut keeps e0, e1 and the head
   # of e2's motif; the structure rows do not reach the policy at this step
\end{lstlisting}
\end{listing*}

\begin{listing*}[t]
\caption{\textbf{Optimization log, action and search.} The same iteration continued: typed action, repair, the cache hit that costs no budget, and the token free local search that reaches the $6.1183$ champion at evaluation~383.}
\label{lst:optlog-search}
\begin{lstlisting}[basicstyle=\scriptsize\ttfamily,breaklines=true]
 llm.chat(...) -> hyp "A single rigid short body with exactly 4 legs and pure pitch
   knee+hip joints (no tail, no extra body segments) minimizes wasted DOF and
   maximizes stride efficiency on flat terrain."
   # it negates the motif just shown: no 1:append_body, no 6:end_tail, no 12/16/18
   # swing+lift joints = the topology change STUCK asked for, taken as a craft
   act {"type":"craft","rule_sequence":[0,1,2,4,10,4,10,5,5,4,10,4,10,5,5]}
 tools.validate(cand) -> invalid (legal prefix = first 8 rules)
 tools.repair(cand)   -> [0,1,2,4,10,4,10,5,3,8,8,8,10,14,14,15,6,7]
 tools.evaluate(...)  -> CACHE HIT r=3.9991: iter 19 repaired to this same trace
   (eval #321), so spent stays 364 and no vf_log line is written for it
 basin: 3.9991 < 6.0374-0.2 -> local-search seed stays the incumbent e0
 deep_local_search(seed=e0): per round donors=archive[:6] ->
   tools.neighbors(cur, n=6, donors) -> evaluate all 6 -> keep round best
   r1 #365-#370 best #369 5.3237 P+[9,2,8,17,8,4,19,9,5] 5 elided in [4.07,4.96]
   r2 #371-#376 best #374 5.6839 P+[9,2,8,5,18,9]        5 elided in [4.00,5.33]
   r3 #377-#382 best #377 6.0090 P+[9,2,8,5,18,8]        5 elided in [3.99,4.43]
   r4 #383-#388 best #383 6.1183 P+[8,8,2,18,8,5]        5 elided in [3.99,4.48]
      -> NEW GLOBAL BEST 6.1183, 20 rules, 3 SHORTER than the 23-rule e0
   r5 #389-#394 best #389 5.6075 P+[8,8,2,5,17,8]  no gain over 6.1183 -> stop
 record improved=true  best 6.0374 -> 6.1183  spent=394  stall reset to 0
== iter 22  spent=394   best=6.1183   stall=0, no STUCK block ==============
 ctx: e0 is now 6.1183 P+[8,8,2,18,8,5] (len 20); e1..e4 are the 6.0374 len 23
 hyp "Refining my best design further will sharpen its joint angles/link lengths ..."
 act {"type":"refine","elite":0} -> cand = tools.archive[0]["rule_sequence"]
   -> tools.evaluate: CACHE HIT r=6.1183 (it is eval #383), 0 budget spent
 deep_local_search(seed=e0)
   r1 #395-#400 best #400 6.1183 P+[8,8,2,18,5,8]  tie, last two rules swapped
   r2 #401-#406 best #404 5.5904  no gain -> stop
 record improved=false  best=6.1183  spent=406  stall=1
== at 500 charged evaluations: 26 iterations, 488 MPC evals, 26 llm.chat calls,
   ~44.4k tokens; craft 22 / refine 4 / recombine 0; archive holds two distinct
   20-rule traces at 6.1183 (first at eval #383) and four at 6.0374
\end{lstlisting}
\end{listing*}

\paragraph{Run statistics.} Counted at $500$ evaluations, the run reaches iteration~26 having spent $488$ real MPC evaluations and about $44{,}400$ LLM tokens over $26$ calls, one proposal call per iteration. Best reward $6.118$, first reached at iteration~21. In this run each local search ran until a round failed to improve or reached \texttt{ls-rounds}, without being cut short by the per-iteration allowance of App.~\ref{sec:appendix-method-details}, so iteration~21 spends $30$ evaluations.

\paragraph{Action mix.} This run is an extreme case of a pattern worth stating. Its policy chose \craft{} twenty-two times, \refine{} four times and \recomb{} not once, yet cross-elite recombination still took place. The automatic search that follows every action is not the typed \refine{} action and is not confined to $\mathcal{N}$. Each of its rounds receives the top six archive entries as donors, so the recombination operator $\mathrm{graft}$ of $\mathcal{X}$ joins the pool whenever a donor distinct from the parent exists, which the trace records as \texttt{donors=archive[:6]}. A policy that never selects the typed action therefore still recombines, without spending a token on the decision.

Across our runs \recomb{} is in fact selected somewhat more often than \refine{}, and the distribution over backbones is very far from uniform. QwQ selects it in $52$ of its $74$ iterations on Slippery Slope and Grok in $46$ of $74$ on Loose Gravel, while a substantial minority of runs, the Flat champion among them, never select it at all. The typed action set therefore does not impose a fixed schedule; it offers a choice that different backbones exercise very differently, which is one more reason the per-terrain winner in Tab.~\ref{tab:terrain-reward} moves from backbone to backbone.

 \section{Hyperparameters}
\label{sec:appendix-hparams}
Tab.~\ref{tab:hparams} lists the default \model{} settings. All experiments use these settings unless stated otherwise, and we do not tune them per terrain or per backbone LLM. The local-search allowance of an iteration depends on the budget and the iteration cap (App.~\ref{sec:appendix-method-details}). The entries group into six families: (i)~the search budget and memory, the evaluation budget $B$ and the elite-archive size $K$; (ii)~the local-search and recombination operators, the number of \refine{} neighbors evaluated per round and the number of hill-climb rounds, together with the number of anchor candidates per decision and the top-$K'$ donor pool of the graft edit; (iii)~the language cap, the maximum rule-sequence length $T_{\max}$; (iv)~the evaluator settings, the number of MPC worker processes and the deterministic controller seed; (v)~the value gate: the over-generation factor $\lambda$, the UCB exploration weight $\beta$, the one-sided reject margin $\delta$, and the ensemble size $M_e$; and (vi)~the three random seeds (search, LLM, controller) that we log for reproducibility. The LLM token cap is implementation-level rather than tuned, and it was never chosen in response to a terrain, a backbone ranking or a measured reward. Note also that \texttt{ls-rounds} is a ceiling rather than a schedule, since the hill climb stops as soon as a round's best reward does not exceed the previous round's (App.~\ref{sec:appendix-method-details}). It ends within two rounds in about ninety percent of iterations and reaches the ceiling in one in a hundred. The PMO and EvoGym instantiations carry their own budgets, stated in App.~\ref{sec:appendix-domains}.

\begin{table*}[t]
\centering
\footnotesize
\setlength{\tabcolsep}{8pt}
\begin{tabular}{@{}llr@{}}
\toprule
Hyperparameter & Symbol / flag & Value \\
\midrule
Evaluation budget & $B$ / \texttt{budget} & $500$ \\
Max agent turns & \texttt{iterations} & $100$ \\
Elite archive size & $K$ & $8$ \\
\refine{} neighbors per round & $n_{\mathrm{nb}}$ / \texttt{neighbors} & $6$ \\
\refine{} hill-climb rounds & \texttt{ls-rounds} & $5$ \\
Anchor candidates per decision & --- & $1$ \\
Graft donor pool & top-$K'$ & $6$ \\
Max rule-sequence length & $T_{\max}$ & $25$ \\
MPC worker processes & \texttt{mpc-procs} & $6$ \\
Controller determinism & \texttt{no-noise}, seed & $0$ \\
LLM temperature / max tokens & --- & $0.5$ / $1536$--$8192$ \\
Value gate: over-generate & $\lambda$ & $4$--$6\times$ \\
Value gate: UCB explore & $\beta$ & $0.25$--$0.5$ \\
Value gate: reject margin & $\delta$ & $0.8$, $1.5$, or $\infty$ \\
Value gate: ensemble members & $M_e$ & $5$ \\
Seeds (search / LLM) & --- & $0$--$4$ \\
\bottomrule
\end{tabular}
\caption{Default \model{} hyperparameters for the RoboGrammar instantiation.}
\label{tab:hparams}
\end{table*}
 \section{Experience Value Model}
\label{sec:appendix-valuefn}
This section details the experience surrogate $V_\theta$ of Sec.~\ref{def:surrogate} (the value model that gates evaluations) including the network, loss, and learning curves referenced there. The surrogate is read-only during search: its scores rank candidates but never enter a reported result, and no past design is loaded into the current archive, so every run still starts cold and every reported reward comes from the true evaluator $E$.

\paragraph{Architecture.}
Each ensemble member is a compact multilayer perceptron (a neural network) implemented in PyTorch. The terrain $\tau$ is mapped to a learned $8$-dimensional embedding $\mathrm{emb}(\tau)$ and concatenated with the design feature $\phi(x)\in\mathbb{R}^{d_\phi}$. As network input, the rule-count histogram $h(x)$ of Eq.~\eqref{eq:phi-hist} is normalized to rule-usage frequencies $h(x)/T$, and each entry of $g(x)$ is divided by a fixed scale constant. The trace length $T$ and the distinct-rule count $\nu(x)$ are computed from the trace itself, and the remaining entries of $g(x)$ from the compiled robot graph, all before any simulation. The concatenation $[\,\phi(x)\,;\,\mathrm{emb}(\tau)\,]$ is passed through the following stack, whose scalar output is the predicted reward $V_\theta(\phi(x),\tau)$:
\begin{center}\footnotesize
\begin{tabular}{@{}lcc@{}}
\toprule
Layer & Output dim & Activation \\
\midrule
Input $[\,\phi(x)\,;\,\mathrm{emb}(\tau)\,]$ & $d_\phi+8$ & --- \\
Linear & $128$ & SiLU \\
Dropout ($p{=}0.1$) & $128$ & --- \\
Linear & $128$ & SiLU \\
Linear (reward head) & $1$ & --- \\
\bottomrule
\end{tabular}
\end{center}

\begin{figure}[!t]
\centering
\includegraphics[width=\columnwidth]{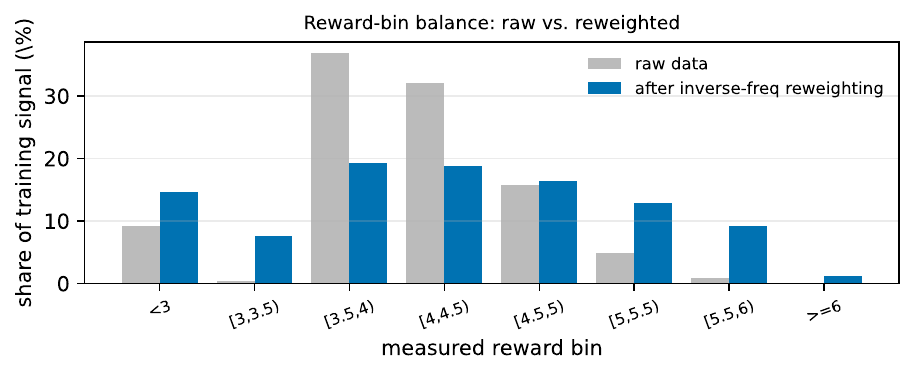}
\caption{\textbf{Reward-bin balance of the value-model training data.} Before and after inverse-frequency reweighting with exponent $0.8$ and weights capped at $30\times$.}
\label{fig:valuefn-balance}
\end{figure}

\paragraph{Training.}
We pool ${\approx}\,40{,}000$ logged rows $(\tau,\phi(x),y)$ from prior runs and hold out a random $15\%$ of rows for validation. This historical split is made at the row level, not by run: $777$ of the $6{,}035$ held-out rows repeat an exact design--terrain pair from the training rows, so the validation figures below are optimistic; App.~\ref{sec:appendix-gate-audit} reports a run-isolated retraining. Rewards are standardized, and each member is fit with the Huber (smooth-$L_1$) loss by Adam (learning rate $10^{-3}$, weight decay $10^{-5}$) for ${\sim}200$ epochs on a bootstrap resample of the training split. Because the log is severely reward-imbalanced (${\approx}85\%$ of designs fall in $[3,5)$ and $<\!1\%$ exceed $5.5$), an unweighted fit regresses toward the ${\approx}4.06$ mean and cannot resolve the winners the gate must keep; we therefore apply reward-bin inverse-frequency sample weights $w\propto(1/\mathrm{count})^{0.8}$ (capped at $30\times$) so rare high-reward designs are up-weighted. Fig.~\ref{fig:valuefn-balance} shows how this reshapes the effective training distribution: the high-reward tail ($\ge5.5$), only ${\approx}0.95\%$ of the raw log, supplies ${\approx}10\%$ of the training signal after reweighting. We train an ensemble of $M_e{=}5$ such networks rather than a single model, because the evaluation gate (Sec.~\ref{def:gate}) needs an uncertainty estimate and not just a point prediction. The members are made to disagree by two independent sources of randomness: each is fit on its own bootstrap resample of the training split (sampling with replacement) and from its own random weight initialization; because the network is non-convex, these alone yield distinct solutions. Their mean is the predicted reward $\mu$ and their standard deviation is the epistemic spread $\sigma$ (Eq.~\eqref{eq:vf-mu-sigma}). By construction $\sigma$ is small where the training log is dense (the members agree) and large on novel, data-sparse designs, where they diverge; this is exactly the signal the acquisition score $\mu+\beta\sigma$ uses to protect promising unknowns from being pruned. A single network would supply $\mu$ but no $\sigma$, collapsing the gate to pure exploitation. The trained ensemble is exported to a torch-free \texttt{.npz} so it runs inside the RoboGrammar simulator container with NumPy alone.

\begin{figure}[!t]
\centering
\includegraphics[width=\columnwidth]{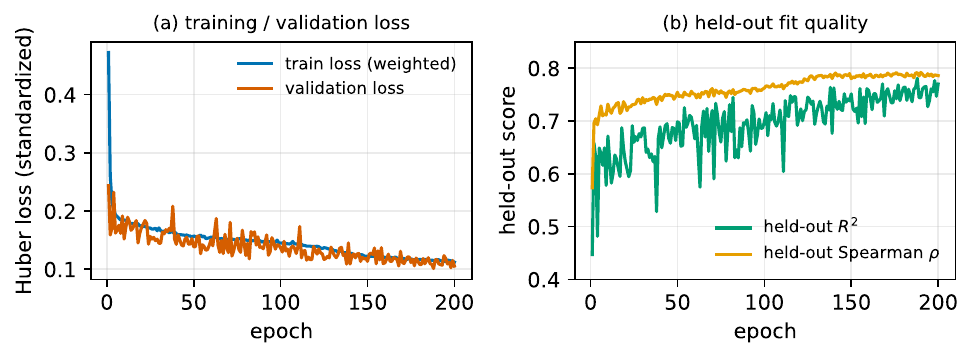}
\caption{\textbf{Value model $V_\theta$ learning curves} for a representative ensemble member: \textbf{(a)}~Huber loss and \textbf{(b)}~held-out $R^2$ and Spearman $\rho$ against epoch.}
\label{fig:valuefn-curve}
\end{figure}

\paragraph{Convergence.}
Fig.~\ref{fig:valuefn-curve} shows training and held-out validation loss falling together (no over-fitting under dropout and weight decay) while the held-out fit quality rises and plateaus by ${\sim}150$ epochs. A single member reaches $R^2\!\approx\!0.77$, Spearman $\rho\!\approx\!0.79$; the $5$-member ensemble attains $R^2=0.79$, $\rho=0.795$. The reweighting trades a small increase in average error for markedly better recall of the high-reward tail, calibrated below.

\begin{figure}[!t]
\centering
\includegraphics[width=\linewidth]{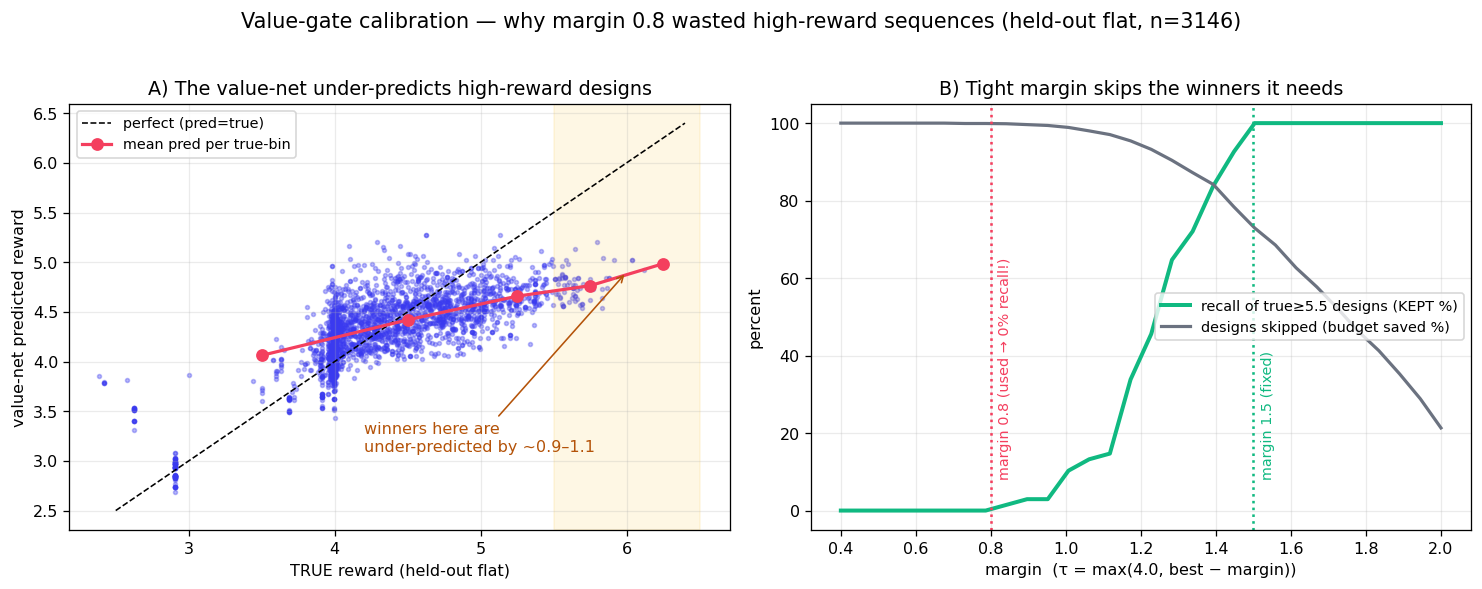}
\caption{\textbf{Value-gate calibration.} \textbf{Left:} mean prediction per true-reward bin on held-out Flat designs. \textbf{Right:} recall of true-$\ge5.5$ designs against the skip threshold.}
\label{fig:calibration}
\end{figure}

\paragraph{Calibrating the experience prior.}\label{sec:analysis}
The value gate accelerated early search in the single-seed Flat/Gemma-4 comparison (Sec.~\ref{sec:experiments}), but a gate is useful only if it preserves the rare high-reward tail. We use Fig.~\ref{fig:calibration} to calibrate the surrogate: aggregate metrics are strong ($R^2=0.79$, Spearman $0.795$), yet candidate selection depends on recall of the best designs rather than average prediction error. We therefore use rebalanced training to keep high-reward candidates while still skipping clearly low-value proposals.

\paragraph{Reward imbalance miscalibrates the surrogate tail.}
The training log is dominated by mediocre designs. Of the $40{,}489$ logged evaluations, $85\%$ fall in $[3,5)$, only $1.0\%$ reach $\ge 5.5$, and just $16$ ($0.04\%$) reach $\ge 6$. A regression surrogate trained on this distribution collapses toward the $\sim\!4.1$ mean and loses resolution in both tails, the imbalanced-regression pathology studied by \citet{yang2021imbalanced}. On a held-out split the prediction bias grows with true reward: designs with true reward in $[5,5.5)$ are under-predicted by $0.54$, those in $[5.5,6)$ by $0.89$, and those above $6$ by $1.08$. Bulk rank metrics hide this because $85\%$ of the data sits in the well-fit middle, but a gate depends precisely on the tail it fits worst.

\paragraph{Keeping winners while skipping weak candidates.}
To measure calibration we use a fixed skip threshold $\vartheta$ on the predicted score, kept distinct from the terrain $\tau$ and from the incumbent-relative threshold $b_i-\delta$ of the online gate (Eq.~\eqref{eq:gate}). Because the raw surrogate under-predicts winners, a threshold must be conservative enough to preserve the true high-reward tail. At $\vartheta=5.2$, held-out recall of true-$\ge5.5$ designs is only $1\%$ for the uncorrected model, which is too low for a selector. This motivates the calibrated threshold used in the ablation and the correction below: the gate should reject proposals only when the surrogate is confident they are far below the incumbent. This is different from reward-model overoptimization, where a single optimizer Goodharts into a proxy's error region~\cite{gao2023overoptimization}, and from offline model-based optimization, where a surrogate over-values geometrically distant designs~\cite{trabucco2021coms}; here the surrogate is a passive filter, so the target is high-reward recall under a one-sided skip rule.

\paragraph{Rebalanced training.}
Reweighting the loss by inverse reward-bin frequency restores tail resolution. The winner under-prediction shrinks from $0.89$ to $0.38$, and recall of true-$\ge5.5$ designs at $\vartheta=5.2$ rises from $1\%$ to $56\%$ (and to $79\%$ at $\vartheta=5.0$) while the gate still skips $73\%$ of candidates. This is the trade a gate should accept: it needs to keep winners, not to fit the mediocre middle.

\paragraph{Takeaway.}
Experience gating can accelerate early search, but it is calibration-sensitive. The useful operating regime is a one-sided filter: keep uncertain or promising designs and skip only proposals predicted to be far below the incumbent. 
 \section{Same-Tool Controller Comparison}
\label{sec:appendix-controllers}
The controller comparison of Sec.~\ref{sec:results} keeps everything except the high-level controller: grammar, tools, archive, local search, evaluation cache, evaluator, budget ($B=500$), iteration cap ($100$), and seed ($0$). The non-LLM controllers are defined as follows.
\begin{itemize}
\item \textbf{Fixed cycle} repeats \craft{}$\to$\refine{}$\to$\recomb{}.
\item \textbf{Stagnation heuristic} applies \refine{} to the incumbent; after at least two consecutive iterations without improvement, it alternates between \recomb{} and \craft{}.
\item \textbf{Uniform random} picks uniformly among the currently available actions.
\end{itemize}
Without an LLM, \craft{} builds a random legal design from the axiom, \refine{} anchors at the incumbent, and \recomb{} grafts another elite onto the incumbent; an action that is not yet available falls back to \craft{}.

\begin{table}[htb]
\centering
\small
\begin{tabular}{@{}lcccc@{}}
\toprule
Controller & Best & Valid & Iter. & LLM calls \\
\midrule
LLM (Gemma-4) & 5.69 & 497 & 82 & 82 \\
Uniform random & 5.47 & 494 & 77 & 0 \\
Fixed cycle & 5.09 & 494 & 76 & 0 \\
Stagnation & 5.06 & 494 & 73 & 0 \\
\bottomrule
\end{tabular}
\caption{\textbf{Same-tool controllers on Flat} (seed $0$, $B=500$ charged calls, of which Valid simulated successfully; $100$-iteration cap, $1{,}536$-token cap, gate disabled).}
\label{tab:controllers}
\end{table}

The LLM controller leads the three non-LLM controllers by $0.22$ (random), $0.60$ (fixed), and $0.62$ (stagnation). Two caveats limit this result. First, it is a single seed. Second, the LLM controller differs from the others not only in when it picks each action, but also in what it proposes for \craft{} and which elites it refines or recombines, so the comparison is between complete controllers. The LLM row took $82$ iterations. Its recorded token count is incomplete because one reply was received without usage metadata, so we do not report its token cost here.
 \section{Explicit Hypotheses}
\label{sec:appendix-hypotheses}
\paragraph{Ablation.}
The no-hypothesis variant uses the same prompts and search state, but the LLM outputs only the action and its arguments, and no hypothesis history appears in later prompts. Tab.~\ref{tab:hypothesis} gives the paired Flat results. The mean paired difference (full minus no-hypothesis) is $-0.01\pm0.08$, so writing hypotheses brings no measurable reward gain at this scale. Two partial seeds on Ridged point the same way: full $4.84$ and $5.12$ versus no-hypothesis $5.09$ and $4.58$ for seeds $0$ and $1$, with one difference of each sign. We therefore present the hypotheses as a record of the policy's stated intent at each step, not as verified causal explanations of the improvements that follow.

\begin{table}[htb]
\centering
\small
\begin{tabular}{@{}lccc@{}}
\toprule
Seed & Full & No hypothesis & Difference \\
\midrule
0 & 5.51 & 5.44 & $+0.07$ \\
1 & 5.35 & 5.36 & $-0.01$ \\
2 & 5.64 & 5.72 & $-0.08$ \\
\midrule
Mean $\pm$ SD & $5.50\pm0.15$ & $5.51\pm0.19$ & $-0.01\pm0.08$ \\
\bottomrule
\end{tabular}
\caption{\textbf{Explicit-hypothesis ablation on Flat} (Gemma-4-31B, $B=500$, $200$-iteration cap, $1{,}536$-token cap, gate disabled).}
\label{tab:hypothesis}
\end{table}

\paragraph{A complete trace.}
To show what the hypotheses do and do not explain, we categorized every iteration of one full Ridged run (seed $0$, final reward $4.84$, $500$ charged calls, $75$ iterations). The LLM chose \craft{} $66$ times, \refine{} $5$ times, and \recomb{} $4$ times. Of the $74$ iterations after initialization, $65$ did not improve the incumbent, so most hypotheses were not borne out by the outcome; $2$ improved it with the candidate built from the LLM's decision; and $7$ improved it only through the local search that followed. The last improvement occurred at iteration $40$. Three iterations illustrate the range.
\begin{itemize}
\item \emph{Iteration 10, \craft{}:} ``Adding a second swing joint to the limbs of elite 0 will increase stride length and ground clearance.'' The proposed trace adds the swing-joint rule, and repair appends a further link rule before evaluation; the candidate raises the incumbent from $4.34$ to $4.49$. The extra swing joint is present, but the evaluated design also changed in two other rules, and the scalar reward cannot confirm the stated mechanism.
\item \emph{Iteration 2, \craft{}:} a hypothesis about adding roll and lift joints. Repair changes the proposed trace, and the candidate scores below the incumbent; the new best is found by the subsequent local search, so the gain cannot be credited to the hypothesis.
\item \emph{Iteration 4, \recomb{}:} combining the limb joints of elite 0 with the body extensions of elite 1. The requested graft is evaluated, but neither it nor the local search improves the incumbent.
\end{itemize}
The hypotheses are therefore a readable record of what the controller attempted and why; they are not, by themselves, verified explanations of the gains.
 \section{Experience Gate: Data and Audit}
\label{sec:appendix-gate-audit}
\paragraph{Data.}
The gate is trained on $40{,}489$ logged evaluations from earlier \model{} and baseline runs on five terrains (Flat $21{,}055$, FrozenLake $6{,}297$, Ridged $5{,}418$, Wall $5{,}246$, Gap $2{,}473$). Collecting them cost one simulator call each; this cost is not charged to the budget of a gated run. The gate's inputs are rule-usage frequencies, structural statistics of the design graph, and a terrain identifier; it sees neither the order of the rules nor any description of the terrain geometry.

\paragraph{Run-isolated retraining.}
The historical split of App.~\ref{sec:appendix-valuefn} is random over rows. We therefore retrained the ensemble with complete runs as the unit of splitting. Of the $40{,}489$ rows, $33{,}303$ could be mapped uniquely to their source run. Runs were assigned by a hash of their identifier, stratified by terrain, to training, validation, and test ($67$/$14$/$14$ runs, $23{,}336$/$4{,}953$/$4{,}997$ designs), and exact design--terrain pairs were purged across partitions. Each of the five members ($21{,}289$ parameters, $106{,}445$ in total) is trained for $60$ epochs with batch size $512$; the ensemble trains in $31.5$\,s on two threads of an AMD EPYC 7313 CPU. On the test runs it reaches Spearman $0.795$, RMSE $0.331$, and $R^2=0.790$ overall; Tab.~\ref{tab:gate-terrain} gives per-terrain values. This is a retrospective audit on the uniquely mapped subset, not a reconstruction of the original checkpoint's training membership.

\begin{table}[htb]
\centering
\small
\begin{tabular}{@{}lcccc@{}}
\toprule
Terrain & $n$ & Spearman & RMSE & $R^2$ \\
\midrule
Flat & 2804 & 0.741 & 0.373 & 0.446 \\
FrozenLake & 594 & 0.746 & 0.289 & 0.502 \\
Ridged & 415 & 0.704 & 0.183 & 0.392 \\
Gap & 428 & 0.671 & 0.238 & 0.407 \\
Wall & 756 & 0.665 & 0.307 & 0.349 \\
\bottomrule
\end{tabular}
\caption{\textbf{Run-isolated test metrics per terrain.} Per-terrain $R^2$ is lower than the pooled value because pooling adds between-terrain variance.}
\label{tab:gate-terrain}
\end{table}

\paragraph{Overhead.}
Over $400$ timed candidates, building the structural features and scoring them with all five members takes $1.11$\,ms at the median ($1.34$\,ms at the $95$th percentile), of which scoring alone is $0.15$\,ms. This is negligible next to one MPC evaluation.

\paragraph{Unseen terrains.}
We also tested transfer to terrains absent from training, using a separate cohort of $113$ complete historical $500$-evaluation runs on all twelve terrains. In each of the twelve folds one terrain is held out entirely; the held-out terrain is represented by the mean of the learned terrain embeddings, and a terrain-blind control sets the terrain input to zero. Each fold is repeated with three training seeds. On held-out Flat the ensemble reaches Spearman $0.756\pm0.002$ (RMSE $0.396$) versus $0.754\pm0.004$ (RMSE $0.406$) for the terrain-blind control. Averaged over the twelve folds, Spearman is $0.673$ versus $0.678$ for the terrain-blind control. Within groups of $24$ held-out candidates, keeping the six top-ranked ones raises the best reward among the kept candidates over a random six by $0.196$ on average ($0.182$ terrain-blind). The gate therefore transfers design-scoring regularities across terrains, but the terrain embedding adds little for unseen terrains, since nothing in the model describes the new terrain's geometry.

\paragraph{Threshold sensitivity.}
Tab.~\ref{tab:threshold} shows how the reject threshold trades recall of high-reward designs ($\geq5.5$) against the fraction of candidates simulated, on the $2{,}804$ run-isolated Flat test designs ($57$ of which reach $5.5$), with the score $\mu+0.25\sigma$. A threshold of $4.48$, selected on the validation runs for balanced accuracy, keeps $56$ of the $57$ high-reward designs while passing $30.8\%$ of candidates. Raw accuracy is misleading here because positives are rare: it rises toward $98\%$ as the threshold rejects every candidate.

\begin{table}[htb]
\centering
\small
\setlength{\tabcolsep}{4pt}
\begin{tabular}{@{}lccc@{}}
\toprule
Threshold & Recall ($\geq5.5$) & Pass rate & Accuracy \\
\midrule
4.25 & 57/57 & 62.2\% & 39.8\% \\
4.48 & 56/57 & 30.8\% & 71.2\% \\
4.50 & 56/57 & 29.3\% & 72.7\% \\
4.75 & 19/57 & 8.3\% & 91.1\% \\
5.00 & 0/57 & 1.0\% & 96.9\% \\
5.25 & 0/57 & 0\% & 98.0\% \\
\bottomrule
\end{tabular}
\caption{\textbf{Reject-threshold sweep on Flat test designs.} Pass rate is the fraction of candidates sent to simulation.}
\label{tab:threshold}
\end{table}

\end{document}